\pdfoutput=1
\documentclass[11pt]{article}
\usepackage[font=libertinus, citestyle=numeric]{kurbanlab}

\DeclareAffiliation{hbku}{%
  College of Science and Engineering, Hamad Bin Khalifa University, Doha, Qatar}

\DeclareAffiliation{tamu}{%
  Department of Computer and Electrical Engineering,
  Texas A\&M University, College Station, TX, USA}

\DeclareAffiliation{iub}{%
  Luddy School of Informatics, Computing, and Engineering,
  Indiana University Bloomington, Bloomington, IN, USA}

\usepackage{xspace}
\usepackage{colortbl}
\definecolor{cvprblue}{rgb}{0.21,0.49,0.74}
\crefname{section}{Sec.}{Secs.}\Crefname{section}{Section}{Sections}
\crefname{table}{Tab.}{Tabs.}\Crefname{table}{Table}{Tables}
\crefname{figure}{Fig.}{Figs.}\Crefname{figure}{Figure}{Figures}
\crefname{equation}{Eq.}{Eqs.}\Crefname{equation}{Equation}{Equations}
\makeatletter
\DeclareRobustCommand\onedot{\futurelet\@let@token\@onedot}
\def\@onedot{\ifx\@let@token.\else.\null\fi\xspace}
\makeatother

\providecommand{\vs}{\emph{vs}\onedot}

\newcommand{\method}{RBA-select\xspace}
\newcommand{\methodlong}{relief bundle adjustment with selection\xspace}
\newcommand{\blindness}{parallax blindness\xspace}
\newcommand{\pthree}{$P(\text{3D})$\xspace}

\newcommand{\dev}{\mathcal{D}}

\newcommand{\placeholder}[3]{\fbox{\parbox[c][#2][c]{\dimexpr#1-2\fboxsep-2\fboxrule}{\centering\small\color{gray}#3}}}
\newcommand{\figorph}[4]{\IfFileExists{#1}{\includegraphics[width=#2]{#1}}{\placeholder{#2}{#3}{#4}}}

\title{Catching and Repairing Parallax Blindness in Feed-Forward 3D Reconstruction}
\RunningTitle{Parallax blindness in feed-forward 3D reconstruction}
\CodeURL{https://github.com/KurbanIntelligenceLab/parallax-blindness}
\Author{\"Omer B{\i}\c{c}akc{\i}o\u{g}lu}{iub}
\Author{Mehmet M. Dalkilic}{iub}
\Author[corresponding=hkurban@hbku.edu.qa, orcid=0000-0003-3142-2866]{Hasan Kurban}{hbku}

\begin{document}
\maketitle

\begin{abstract}
Reliable feed-forward (FF) 3D reconstruction hinges on parallax, not appearance, deciding the 3D when
the two disagree. We show that they suffer from \emph{\blindness}: when their learned prior conflicts with parallax,
they follow the prior. To test it, we develop twin sequences: a real scene and a flat print of it, filmed with the same camera motion.
So only parallax tells them apart. Eight FF models read the flat print as the depicted scene long after classical geometry 
detects the plane, and mispredict the camera motion too. Worse, they hide the error through the bas-relief ambiguity, 
shrinking the camera motion to fit the false relief, so self-consistency checks miss it but measured parallax does not. 
Building on this diagnosis, we propose \method, a training-free test in which the model's relief and a plane, each with its own
cameras, compete to explain the optical flow. One frozen setting, applied unchanged to eight models, lowers prints read as 3D from up to 94\% to under
20\% and repairs the cameras, while leaving real scenes almost untouched. 
\end{abstract}

\begin{figure}[t]
\centering
\includegraphics[width=\linewidth]{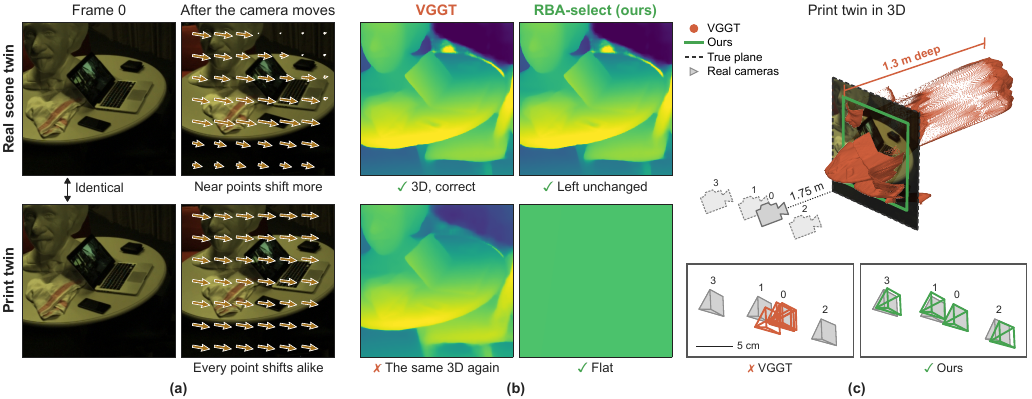}
\caption{\textbf{Parallax blindness.} A real scene and a flat print of it share frame 0 and differ only in parallax.
(a)~Camera images; arrows show how far each point moves by frame 3. (b)~Depth maps (bright = near): VGGT draws the same relief
for both, and \method leaves the scene unchanged and flattens the print. (c)~The print in 3D on its true plane (cameras not to
scale), with the cameras magnified below: VGGT's path is \(6\times\) too short and its direction \(79^\circ\) wrong; \method's
direction is \(3^\circ\) off.}
\label{fig:teaser}%
\end{figure}

\section{Introduction}
\label{sec:intro}

Feed-forward (FF) 3D reconstruction models such as DUSt3R~\cite{wang2024dust3r}, VGGT~\cite{wang2025vggt} and
\(\pi^3\)~\cite{wang2025pi3} rebuild a scene and its cameras from a few images in one fast, calibration-free forward
pass, match classical pipelines on standard benchmarks~\cite{wang2025vggt}, and increasingly serve as the front end of scanning, mapping
and robotics systems. Yet a network can draw on two sources of evidence for such a reconstruction: the parallax between the views, which classical geometry \emph{measures}, and the 3D shape that scenes of this appearance usually have, which the network can \emph{recall}. On ordinary scenes the two sources agree, so benchmarks cannot tell them apart.

They part ways when appearance and motion disagree. A phone that moves past a poster or a television sees a picture of
a room, but the motion it measures is that of a flat surface. A television or monitor appears in 39\% of the room
scans of ARKitScenes~\cite{baruch2021arkitscenes}. We find that, when such a picture fills the view, FF models follow appearance and ignore the parallax that shows the surface is flat. We call this \textbf{\blindness}. The cost is not only a wrong depth map; the cameras go wrong as well,
and nothing in the output flags the error. The failure has been observed with visual illusions~\cite{yao2025illusion},
3D mirages~\cite{nguyen2026mirage} and printed faces~\cite{jiang2026subspaces}. How large it is, why the models cannot
notice it, and whether it can be fixed without training are open questions.

To measure it, we build \emph{twin sequences} (\cref{fig:teaser}): a real scene and a flat print of it, filmed with the
same camera motion. The first frames show the same image, so only parallax tells the twins apart, and the camera shift
\(s\) sets how much parallax there is. A model that measures parallax reports a flat print as flat once the camera has
moved enough for parallax to show it.

Eight FF models fail this test, and the diagnosis explains why in three findings. \emph{They do not use parallax when appearance disagrees}. On rendered twins, a classical statistic separates prints from scenes below \(s=0.01\). Seven of the eight models cannot do so even at \(s=0.64\) (the eight, DA3, partly uses parallax and succeeds only at \(s=0.14\)). The models need at least \(14\)--\(64\times\) more camera motion. \emph{They know, but the output does not}: a
linear probe on late-layer features separates the twins almost perfectly, while the depth and the confidence barely
do. \emph{They cannot tell}: on a print, the models keep the false relief and shrink their predicted camera motion
until the two explain the images which we call \textbf{camera compensation}. The output then agrees with
itself, so checks of a model against itself barely notice the error. Finally, the failure appears only when a picture fills the frame, and the camera must move sideways, not just turn, for parallax to show it.

Each finding calls for one part of a cure, and together they give our method \method. It explains the optical flow of a short window twice, as the model's relief and as a plane, each with its own cameras. It flattens the output only when the motion rules the relief out, otherwise the output stays unchanged. It needs no training and no access to the model's internals. 
One rule, frozen once on a development set, lowers the prints read as 3D at \(s=0.08\) from up to
94\% to under 20\% on all eight models, cuts the cameras' direction error from 41--77\(^\circ\) to 6--33\(^\circ\) on the prints it flattens
and rarely changes a real scene (\cref{sec:real}). It holds on a fresh dataset, under
criteria fixed before we downloaded it, and in the physical world. On phone clips of paper prints of four rooms
VGGT reads every print as 3D, about as deep as the room, and \method flattens 13 of 16 print clips and none of the 16 room clips (\cref{sec:real}, \cref{fig:qualitative}).

In this paper, we make the following contributions:
\begin{itemize}[leftmargin=*,itemsep=0pt,topsep=1pt]
  \item We introduce twin sequences, a controlled test of whether FF models use parallax.
  \item We reveal parallax blindness in eight FF models, and show that camera compensation hides it from every check
  that compares a model with itself.
  \item We propose \method, a training-free check in which the model's relief and a plane, each with its own
  cameras, compete to explain the measured flow. When the plane wins, it returns a flat reconstruction with repaired
  cameras.
  \item We demonstrate that one frozen setting, shared by eight models, removes most of these errors and leaves real scenes almost untouched, both on real data (paper prints filmed with a phone) and on a fresh dataset evaluated only once.
\end{itemize}

\section{Related Work}
\label{sec:related}
\begin{figure*}[t]
\centering
\includegraphics[width=\linewidth]{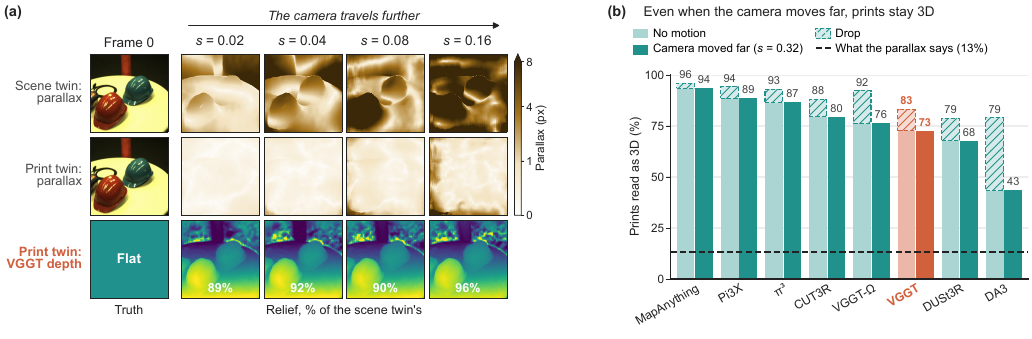}
\caption{\textbf{More parallax, same 3D.} (a) As the camera travels further, the parallax of the scene twin grows and
the print twin shows none, yet VGGT draws the same relief on the print at every shift (\% of its relief on the scene twin). (b) Prints each model reads as
3D with no motion (light) and at \(s=0.32\) (dark). A model that used parallax would drop toward
the dashed line, the classical statistic (13\%).}
\label{fig:analysis}
\end{figure*}

\paragraph{Learned depth leans on appearance}
Single-image networks read depth from cues such as vertical position~\cite{vandijk2019neural}, convolutional networks
favour texture over shape~\cite{geirhos2019imagenet}, and single-view 3D networks mostly recognise rather than
reconstruct~\cite{tatarchenko2019what}. Pictures that depict depth fool learned models too: 3DVI~\cite{yao2025illusion}
shows that monocular and stereo depth models, and DUSt3R and VGGT, are fooled by visual illusions such as printed
pictures and screens, 3D Mirage~\cite{nguyen2026mirage} probes such 3D hallucinations in monocular depth and tames them
with trained adapters, and VGGT reconstructs printed faces as real ones~\cite{jiang2026subspaces}, a concern for face
anti-spoofing~\cite{liu2018antispoofing}. These studies vary the illusion but not the parallax, so they cannot tell
whether a model ignored the motion or had none to use; they evaluate the depth but not the cameras; and their fixes
need training~\cite{nguyen2026mirage,jiang2026subspaces} or a stereo pair and a vision-language
model~\cite{yao2025illusion}. We vary the parallax with ground truth, show that the cameras fail with the depth and hide the
error (\cref{sec:tell}), and repair both without training.

\paragraph{Measured geometry in learned reconstruction}
Robust consistent video depth~\cite{kopf2021robust}, MegaSaM~\cite{li2025megasam} and VGGT~\cite{wang2025vggt} refine
learned depth or cameras by bundle adjustment (BA). BA refines the cameras around the depth it is given, so it keeps a
false relief (\cref{sec:baselines}); we instead test the depth against an alternative explanation of the motion.

\paragraph{Plane-versus-3D tests}
Plane plus parallax splits image motion into a homography and a residual
parallax~\cite{sawhney1994parallax,irani1996parallax}. The bas-relief ambiguity trades relief against camera translation
under small motion~\cite{szeliski1997shape}. Model selection between a homography and a fundamental
matrix~\cite{torr1998geometric,kanatani1998geometric} and the dominant-plane test~\cite{chum2005two} keep structure from
motion (SfM) away from degenerate planes. A plane's homography has two valid
decompositions~\cite{faugeras1988motion,malis2007deeper}. We reuse these ingredients, but where a classical test weighs a
plane against unknown 3D structure, we weigh it against the model's own relief, and refit the cameras for each so that
neither inherits the model's compensated cameras.

\paragraph{Probing, verifying and adapting FF models}
Probes find 3D awareness in image features~\cite{elbanani2024probing} and epipolar geometry inside DUSt3R, VGGT and
DA3~\cite{bratulic2025geometric}. RobustVGGT~\cite{han2026emergent} reads one layer of VGGT to reject outlier views
without training. Other work checks a model with itself, through its own
matches~\cite{liu2026suremap}, feature probes~\cite{srinivasan2026vggt} or perturbed inputs~\cite{mahdi2026revar3r}, or
adapts it at test time for consistency~\cite{yuan2025test3r,youn2026selfgeometry,zhou2026tco}. On a print, camera
compensation leaves such checks blind and such consistency already satisfied (\cref{sec:tell,sec:baselines}). Our check is complementary: it brings evidence from outside the model.

\section{Do FF Models Use Parallax?}
\label{sec:analysis}

A model that uses parallax must follow it, compute its evidence, notice when its output contradicts that evidence, and
do so whenever the motion carries it. We therefore ask four questions (\cref{sec:use,sec:know,sec:tell,sec:when}),
each ending with what it implies for a fix.

\subsection{Twin sequences}
\label{sec:twins}

Two views of a plane are related by a homography; two views of a 3D scene are not, once the camera
translates~\cite{irani1996parallax,hartley2003multiple}.

\paragraph{Construction} A twin pair is two 4-frame sequences with the same camera motion. The \emph{scene twin} shows
a real scene; the \emph{print twin} shows frame 0 of the scene twin as a fronto-parallel picture at the scene's median
depth, filling every frame. Frame 0 is the same image in both twins, up to the re-noising step; the twins differ only in
how the image moves. The camera shift \(s\) is the camera's travel over the window divided by the median scene depth.

\paragraph{Data and measures} Rendered twins come from Hypersim~\cite{roberts2021hypersim}. Real-frame twins
come from TUM RGB-D~\cite{sturm2012benchmark} and ETH3D~\cite{schops2019bad}: we use their real frames, sensor depth and
ground-truth (GT) poses (72 recordings, 7{,}334 pairs). We denoise and re-noise both twins, so that a
single-frame network cannot tell them apart (AUROC 0.50, chance). The \emph{relief} of a depth
map is the spread of its inverse depth around the best-fitting plane. A model reads a print as 3D when its relief
exceeds half the true relief of its scene twin, and \pthree is the share of prints read as 3D. As a classical yardstick we use the
share of SIFT matches~\cite{lowe2004distinctive} that a homography cannot explain, and \(d'\) for how well a score
separates prints from scenes (\(d'=1\): a clear separation; Supp.~\ref{sec:supp_twins}).

\paragraph{Models} VGGT~\cite{wang2025vggt}, VGGT-\(\Omega\)~\cite{wang2026vggtomega}, \(\pi^3\)~\cite{wang2025pi3}, Pi3X~\cite{wang2025pi3},
MapAnything~\cite{keetha2026mapanything}, Depth Anything~3 (DA3)~\cite{lin2026da3}, CUT3R~\cite{wang2025cut3r} and
DUSt3R~\cite{wang2024dust3r}, with their released weights. MASt3R~\cite{leroy2024mast3r} reads only 28\% of rendered
scenes as 3D even without motion, so we leave it out.

\begin{table}[t]
\centering
\caption{\textbf{Eight FF models read prints as 3D; one frozen rule repairs them.} \(d'{=}1\): shift at which the
model separates rendered twins (classical statistic: \(<0.01\)). Prints read as 3D at \(s=0.08\), base \(\rightarrow\)
\method, and scene cost (drop in real scenes read as 3D, in points), pooled and at the worst shift; TUM / ETH3D.
Intervals: Supp.~Tab.~\ref{tab:supp_models_ci}. \(^\ast d'=0.99\).}
\label{tab:models}\label{tab:sevenmodels}
\footnotesize
\setlength{\tabcolsep}{2.6pt}
\begin{tabular}{@{}lccccc@{}}
\toprule
 & & \multicolumn{2}{c}{Prints read as 3D (\%) \(\downarrow\)} & \multicolumn{2}{c}{Scene cost (points) \(\downarrow\)} \\
\cmidrule(lr){3-4}\cmidrule(l){5-6}
Model & \(d'{=}1\) & TUM & ETH3D & pooled & worst \(s\) \\
\midrule
VGGT        & \(>0.64\) & 84 \(\rightarrow\) \textbf{16} & 75 \(\rightarrow\) \textbf{15} & 0.8 / 0.5 & 1.9 / 4.1 \\
VGGT-\(\Omega\) & \(>0.64\) & 94 \(\rightarrow\) \textbf{17} & 82 \(\rightarrow\) \textbf{18} & 0.7 / 0.7 & 1.9 / 4.1 \\
\(\pi^3\)   & \(>0.64\) & 90 \(\rightarrow\) \textbf{16} & 91 \(\rightarrow\) \textbf{16} & 0.6 / 1.3 & 2.4 / 4.1 \\
Pi3X        & \(>0.64\) & 93 \(\rightarrow\) \textbf{13} & 92 \(\rightarrow\) \textbf{17} & 0.4 / 0.4 & 1.4 / 1.4 \\
MapAnything & \(>0.64\)\rlap{\(^\ast\)} & 94 \(\rightarrow\) \textbf{12} & 94 \(\rightarrow\) \textbf{10} & 1.6 / 5.3 & 3.8 / 26.0 \\
DA3         & 0.14      & 71 \(\rightarrow\) \textbf{14} & 56 \(\rightarrow\) \textbf{14} & 0.6 / 0.3 & 1.1 / 0.6 \\
CUT3R       & \(>0.64\) & 85 \(\rightarrow\) \textbf{11} & 83 \(\rightarrow\) \textbf{8}  & 1.3 / 3.0 & 4.3 / 20.5 \\
DUSt3R      & \(>0.64\) & 75 \(\rightarrow\) \textbf{7}  & 72 \(\rightarrow\) \textbf{9}  & 0.4 / 1.1 & 1.4 / 8.2 \\
\bottomrule
\end{tabular}
\end{table}

\subsection{Do they use parallax? Not when appearance disagrees}
\label{sec:use}

A model that measures parallax reports a flat print as flat once the camera has moved enough for parallax to show it.
None of the eight does (\cref{tab:models}). On rendered twins the classical statistic separates prints from scenes at
our smallest shift (\(d'=2.96\) at \(s=0.01\)), while seven models never reach \(d'=1\) up to \(s=0.64\) and DA3 reaches
it at \(s=0.14\): a gap of at least 14--64\(\times\) in camera motion. On real-frame twins the models read 56--94\% of the prints as 3D at \(s=0.08\), and
the share barely falls as the camera travels further (\cref{fig:analysis}); only DA3, which partly uses parallax, falls
below half, and only on ETH3D. The same holds on a fresh dataset, ScanNet++~\cite{yeshwanth2023scannet} (\cref{tab:baselines}). The cameras fail with the depth: on the prints that our rule later flattens, VGGT's direction of
travel is off by 66\(^\circ\) / 77\(^\circ\) (TUM / ETH3D), against 14\(^\circ\) on real ETH3D keyframe sequences.

\noindent\textbf{Insight:} the models do not use the given parallax, so a fix must measure it outside the model.

\subsection{Do they know? Yes, but the output ignores it}
\label{sec:know}

\begin{figure}[t]
\centering
\includegraphics[width=0.6\linewidth]{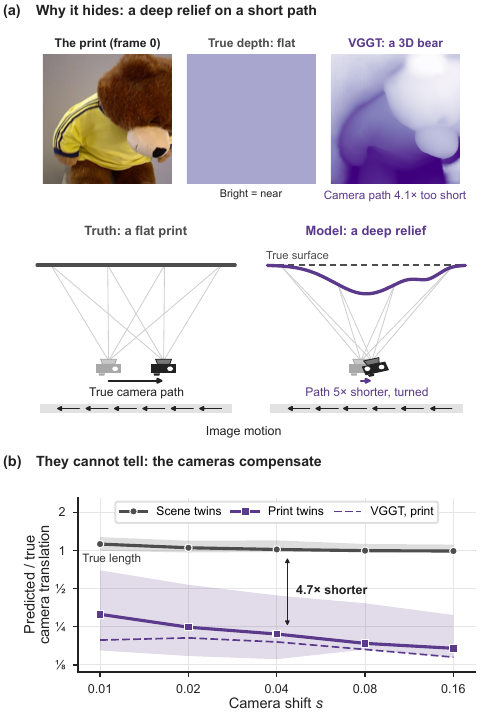}
\caption{\textbf{They cannot tell: camera compensation.} (a) Top: a real print twin (TUM); VGGT draws a 3D
bear and shortens its camera path 4.1\(\times\). Bottom, a sketch from above of why the images still agree: a deep relief
seen from a 5\(\times\) shorter, turned path moves the image almost like the flat print seen from the true path;
\method measures the small remainder. (b) Predicted over true camera translation (median and range over seven models;
VGGT dashed): scenes get about the true length, prints 4--6\(\times\) less in the median (2--7\(\times\) across models).}
\label{fig:know}
\end{figure}

A linear probe~\cite{elbanani2024probing} on each layer's features separates print from scene twins at \(s=0.04\) with
an AUROC of 0.97 on VGGT's last layers and 0.96 on \(\pi^3\)'s, while the outputs, depth flatness and confidence, reach
only 0.52--0.56. Without motion (\(s=0\)) and on randomly initialised networks the probe is at
chance. In this sense the models \emph{know} that the print is flat but their output does not show it. So, the evidence is linearly readable from their features. Given
the true cameras, the output uses it only in part. Even then, MapAnything still reads 69\% / 75\% of the real-frame prints as 3D at
\(0.04\le s\le0.16\). Nor can a fix simply read the features, because a probe trained on the twins does not transfer to real captures (Supp.~\ref{sec:supp_analysis}).

\noindent\textbf{Insight:} the evidence is computed but not used, so a fix can act on the output, without retraining.

\subsection{Can they tell? No: camera compensation}
\label{sec:tell}

\begin{table}[t]
\centering
\caption{\textbf{Self-checks are blind; competing explanations are not.} AUROC for telling print from scene twins
(0.5 is chance), range over the eight models; per model in Supp.~Tab.~\ref{tab:supp_selfcheck}.}
\label{tab:selfcheck}
\small
\setlength{\tabcolsep}{4pt}
\begin{tabular}{@{}lcc@{}}
\toprule
AUROC, eight models & \(s=0.04\) & \(s=0.08\) \\
\midrule
\multicolumn{3}{@{}l}{\emph{The model checks itself}} \\
\quad Confidence                     & .49--.63 & .51--.70 \\
\quad Multi-view depth consistency   & .38--.55 & .39--.58 \\
\quad Output variance                & .40--.53 & .41--.52 \\
\quad Reprojection residual \vs flow & .38--.57 & .38--.62 \\
\quad Own attention matches\(^{a}\)  & .35--.36 & .35 \\
\midrule
\multicolumn{3}{@{}l}{\emph{Checks against the measured flow}} \\
\quad Plane \vs relief, deviance\(^{c}\) & .96--.99 & .98--1.0 \\
\quad \method score                  & .83--.89 & .89--.95 \\
\quad Homography + our gate\(^{b}\)  & .85--.92 & .95--.99 \\
\bottomrule
\multicolumn{3}{@{}l}{\footnotesize \(^{a}\)VGGT and \(\pi^3\). \(^{b}\)Ungated: 1.0, but it also flattens pure rotations.}\\
\multicolumn{3}{@{}l}{\footnotesize \(^{c}\)Ungated; the \method score is \(\tfrac12\) where the gate abstains.}
\end{tabular}
\end{table}

Nothing in the output flags the error, because the output is consistent with itself. On a print, the models keep the false
relief and shrink their predicted camera motion. Seven of them give a print two to seven times less translation than its scene twin, whose translation is close to the truth. DUSt3R shrinks it less, because its alignment inflates the motion on both twins (\cref{fig:know}b; Supp.~\ref{sec:supp_analysis}).
A deep relief seen from a short
baseline moves the image almost like a flat picture seen from the true baseline: the bas-relief ambiguity of
SfM~\cite{szeliski1997shape}, settled on the wrong side (\cref{fig:know}a). This camera compensation defeats every
check that compares a model with itself (\cref{tab:selfcheck}). Across the eight models at \(s=0.04\) and 0.08, no
self-check separates prints from scenes with an AUROC above 0.70, and several fall below 0.5. In contrast, checks
against the measured flow, in which a plane with its own cameras competes to explain it, separate the twins.

\noindent\textbf{Insight:} the error is invisible from inside the model, so a fix must compare competing explanations
of the measured motion, each with its own cameras.

\subsection{When does it happen?}
\label{sec:when}

The failure is concentrated where parallax is the only cue. Pasted into a real scene instead of filling the view, the
same pictures are read as 3D far less often (11--18\% at \(s\ge0.04\), against 84\% / 74\% for VGGT's print twins),
mostly from context rather than measurement (Supp.~\ref{sec:supp_analysis}). Motion exposes a print only once the camera translates. A pure rotation absorbs about 94\% of the image motion that a translation gives a print, so the rest reaches our gate only at \(s\approx0.01\)(\cref{sec:smalls}).

\noindent\textbf{Insight:} decide on frame-filling sequences, only when the motion shows translation, and use a
gyroscope if available.

\section{\method}
\label{sec:method}

\begin{figure*}[t]
\centering
\includegraphics[width=\linewidth]{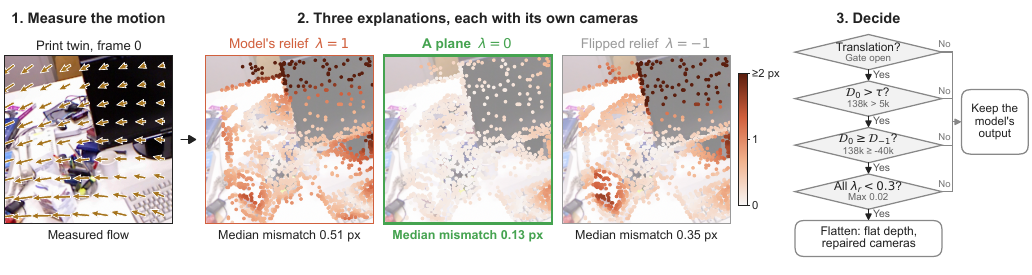}
\caption{\textbf{\method on one window} (a TUM print twin). (1) The optical flow, measured
outside the model. (2) The model's relief, a plane and the flipped relief, each fitted with its own cameras; dots show
how far each point lands from where the flow says it went. The plane explains the
motion best. (3) The frozen rule on this window: every check passes, so the output is flattened; any failed check
returns the model's output unchanged.}
\label{fig:method}
\end{figure*}

\method (\methodlong) is the cure that follows from this diagnosis. First, it measures the parallax outside the model, with
optical flow. Second, it decides at the output, by letting competing explanations, each with its own cameras, explain that flow. Finally, it acts only when
the motion shows translation. It explains the measured image motion as the model's relief (its inverse depth minus the
best-fitting plane), as a plane and as the flipped relief (\cref{fig:method}). It returns a flat reconstruction with
repaired cameras only when the motion rules the relief out. Unlike a classical plane test, it asks whether a plane fits
the motion better than the model's own relief, so that one threshold can serve every camera motion.

\subsection{Three hypotheses on measured flow}
\label{sec:hypotheses}

For each window of $V=4$ frames, the only evidence we use is the \emph{measured flow}. We compute it with
RAFT~\cite{teed2020raft} from frame~0 to each later frame $k$. In each frame we keep up to 1{,}500 matches
$(\mathbf{x}_i,\mathbf{x}'_{ik})$ that are textured and consistent forward and backward. KLT tracks give the same
result (Supp.~\ref{sec:supp_matchers}).

We then build a family of depth maps around the model's output, the \emph{relief family}. Let $\rho_0=1/D_0$ be the
model's inverse depth for frame~0. Its best affine fit over the normalised image coordinates $(u,v)$ is the model's
\emph{layout plane} $\pi(u,v)$. The family blends the two:
\begin{equation}
  \rho_\lambda(u,v) = (1-\lambda)\bigl(\pi(u,v) + a\,u + b\,v\bigr) + \lambda\,\rho_0(u,v).
  \label{eq:relief}
\end{equation}
Here $\lambda=1$ is the model's own depth and $\lambda=0$ is a plane, tilted by the slant $(a,b)$. The value
$\lambda=-1$ gives the \emph{flipped relief}, which acts as a guard. A hollow surface that the model reads as convex is
explained best by the flipped relief, not by a plane, so it must not be flattened.

\emph{Each hypothesis gets its own cameras.} We back-project each frame-0 pixel with inverse depth $\rho_\lambda$,
using the focal length $\phi f_0$, where $f_0$ is the model's. We move the point by the pose $(R_k,\mathbf{t}_k)$ and
project it into frame~$k$, which predicts the match $\hat{\mathbf{x}}_{ik}$. For each $\lambda\in\{1,0,-1\}$ we then fit
\begin{equation}
  C_\lambda = \min_{a,\,b,\,\phi,\,\{R_k,\mathbf{t}_k\}} \;\sum_{k=1}^{V-1}\sum_{i} h\bigl(\hat{\mathbf{x}}_{ik}-\mathbf{x}'_{ik}\bigr).
  \label{eq:cost}
\end{equation}
Here $h$ is the Huber loss~\cite{huber1964robust} with a scale of 1\,px, and a weak prior keeps $\phi$ near 1. A plane
can thus move its cameras as freely as the model's relief can. A further fit with a free $\lambda$ serves the gate and
the fit check below.
\subsection{When to flatten}
\label{sec:decision}

The output changes only if all of the following tests pass; otherwise it is returned bit for bit.

\paragraph{Translation gate}
We fit each frame's best pure rotation with a free focal length. A frame carries translation evidence if this
fit leaves a median error above 0.8\,px and at least 0.3\,px above the joint fit's. Without such a frame the rule abstains.

\paragraph{Fit check}
The joint fit must explain the motion, with a median error of at most 1.5\,px; otherwise the rule abstains.

\paragraph{Deviance test}
We compare the hypotheses by their deviance from the model's relief,
\begin{equation}
  \dev_\lambda = \frac{2\,(C_1-C_\lambda)}{\hat\sigma^2},
  \label{eq:deviance}
\end{equation}
where $\hat\sigma = 1.4826\,\operatorname{median}_i|r_i|$ is a robust scale of the residuals of the best-fitting
hypothesis. The plane must beat the model's relief by a wide margin, $\dev_0>\tau=5000$, and fit at least as well as
the flipped relief, $\dev_0\ge\dev_{-1}$.\footnote{$\dev$ is a calibrated score, not a likelihood ratio: residuals of
neighbouring flow vectors are correlated, which is why $\tau$ is large and is set on development data.}

\paragraph{Regional gains}
A single relief gain for the whole frame can flatten a real scene whose model relief is wrong only in parts. We
therefore refit the relief with a separate gain $\lambda_r$ for each cell of a $3\times3$ grid on frame~0, sharing the
cameras, focal length and slant, and flatten only if $\lambda_r<0.3$ in every cell with at least 100 correspondences.

\paragraph{A graded score}
The same evidence gives a calibrated \emph{parallax-blindness score} ($\tfrac12$ when the rule abstains), which
separates VGGT's prints from scenes with an AUROC of 0.92 at \(0<s<0.04\) and 0.98 above
(Supp.~\ref{sec:supp_method}).

\subsection{A consistent flat output}
\label{sec:flatoutput}

When the rule fires, it replaces the whole window. In this case frame~0 takes the plane of the flat fit, each later camera is
refitted with this plane held fixed, and each frame's depth is the plane seen from its camera. The flat fit can land in either of the two valid decompositions of the plane's
homography~\cite{faugeras1988motion,malis2007deeper}; \emph{plane-twin selection} refits both and keeps the one with
the lower robust reprojection cost. \method
takes 3.0\,s per window (median) with VGGT (0.15\,s for VGGT itself), which suits checking a capture or its
keyframes, not a live stream.

\subsection{With a gyroscope}
\label{sec:gyro}

Below \(s\approx0.02\) the gate stays closed. A gyroscope measures the rotation, but its error looks like
translation. We therefore let each frame's rotation vary within \(\pm3\sigma\) of the reading, with \(\sigma\) the gyroscope's error measured on
development data, and test ``no translation'' against the best rotation in this box. Only \(\tau\) is re-chosen on
development data (\(5\cdot10^{4}\)).

\section{Experiments}
\label{sec:experiments}

A cure for \blindness must (i) catch it, (ii) leave real scenes alone, (iii) repair the cameras, (iv) stay safe when the
camera barely moves, and (v) work on any model without training. We answer each in turn.

\begin{figure*}[t]
\centering
\includegraphics[width=\linewidth]{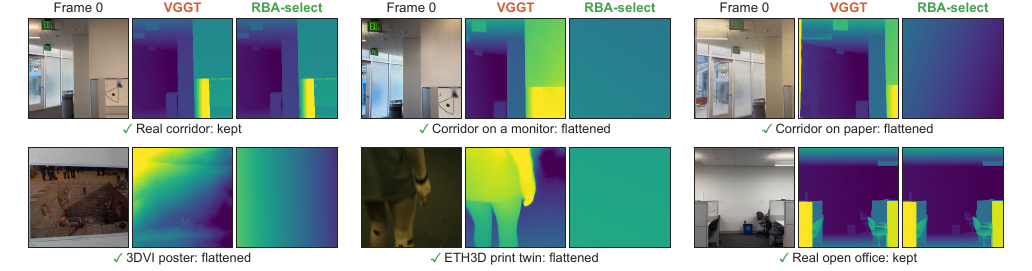}
\caption{\textbf{Real rooms are kept, flat surfaces are flattened} (\method on VGGT). Top: one corridor filmed with a
phone, as the real room, as a photo on a monitor and as a paper print. Bottom: a poster, a real-frame print twin and a
second real room. Failure cases: Supp.~Fig.~\ref{fig:supp_failures}.}
\label{fig:qualitative}
\end{figure*}

\subsection{Protocol}
\label{sec:protocol}

Every threshold was set once, on a development set of 2{,}230 windows from ten TUM recordings that share no recording
with the test set. We fixed the criterion before seeing any development result, which asked us to flatten as many prints as possible while
losing at most two points of real scenes pooled over \(s>0\) and five at any shift. ETH3D is used only for testing.
On the test twins, changing one constant at a time moves the prints by at most 5 points and keeps the pooled scene cost at or below 2 points, and
re-running the rule gives the same decision on 98.4\% of the development windows. The test twins were read during
development, and Supp.~\ref{sec:supp_protocol} lists every read and the two refinements adopted after them. We then froze
the pipeline, downloaded ScanNet++~\cite{yeshwanth2023scannet} and evaluated it once under pre-registered criteria.
Results are for VGGT on the real-frame twins of TUM / ETH3D unless stated. The \emph{scene cost} is the drop, in
points, of real scenes read as 3D.

\subsection{Baselines on the same evidence}
\label{sec:baselines}

\begin{table*}[t]
\centering
\caption{\textbf{Baselines on the same evidence} (VGGT; TUM / ETH3D). No method is lowest on every count. Among the rows
within our scene criterion that flatten almost no rotations, \method leaves the fewest prints 3D at \(s\ge0.04\).
\(^{a}\)Subset, where \method leaves 14 / 17\%. \(^{b}\)At \(s\ge0.04\) only, on the same subset. --: not applicable (base model) or not run (the BA baselines were run at \(s\ge0.04\) only). Curves and intervals: Supp.~\ref{sec:supp_curves}, \ref{sec:supp_protocol}.}
\label{tab:baselines}
\small
\setlength{\tabcolsep}{5pt}
\begin{tabular}{@{}lccccc@{}}
\toprule
 & \multicolumn{2}{c}{Prints read as 3D (\%) \(\downarrow\)} & \multicolumn{2}{c}{Scene cost (points) \(\downarrow\)} &
 Rotations \\
\cmidrule(lr){2-3}\cmidrule(lr){4-5}
Method (VGGT; TUM / ETH3D) & \(0<s<0.04\) & \(s\ge0.04\) & pooled \(s>0\) & \(s=0.01\) & flattened (\%) \(\downarrow\) \\
\midrule
Base model                                   & 85 / 81 & 84 / 74 & -- & -- & 0 / 0 \\
\midrule
\multicolumn{6}{@{}l}{\emph{Refining the model's own output}} \\
\quad BA of VGGT\(^{a}\)       & -- & 34 / 50 & 9 / \(-1\)\(^{b}\) & -- & -- \\
\quad BA with a relief prior, ungated        & -- & 66 / 51 & 4.8 / 3.7 & -- & -- \\
\quad BA with a relief prior, gated          & -- & 83 / 72 & 1.0 / 0.7 & -- & -- \\
\midrule
\multicolumn{6}{@{}l}{\emph{Classical plane tests on the same frames}} \\
\quad SIFT plane test                        & 17 / 39 & 19 / 35 & 0.0 / 0.5 & 0.0 / 4.1 & 83 / 56 \\
\quad SIFT plane test + our gate             & 56 / 52 & 24 / 37 & 0.0 / 0.5 & 0.0 / 1.4 & 0 / 0.1 \\
\quad RAFT plane test + our gate             & 52 / 28 & 29 / 34 & 1.2 / 0.2 & 6.7 / 4.1 & 0 / 0.6 \\
\midrule
\multicolumn{6}{@{}l}{\emph{Ablation of \method} (more in Supp.~Tab.~\ref{tab:supp_ablation})} \\
\quad A free relief gain instead of a plane  & 53 / 25 & 11 / 7 & 11.4 / 9.9 & 24.8 / 27.4 & 0 / 0 \\
\midrule
\rowcolor{cvprblue!10}\textbf{\method}                             & 65 / 47 & 19 / 17 & 0.8 / 0.5 & 1.9 / 4.1 & 0 / 0.6 \\
\midrule
\multicolumn{6}{@{}l}{\emph{Fresh pre-registered test: ScanNet++, 44 recordings, read once}} \\
\quad Base model                             & 93 & 95 & -- & -- & -- \\
\quad \method                                & 52 & 17 & 0.2 & -- & 0 \\
\bottomrule
\end{tabular}
\end{table*}

\paragraph{It catches parallax blindness} At \(s\ge0.04\), \method lowers the prints VGGT reads as 3D from
84\% / 74\% to 19\% / 17\%, while real scenes lose less than one point (\cref{tab:baselines}). Smaller shifts are
harder (\cref{sec:smalls}).

\paragraph{Refining or retraining the model does not} Alternatives that start from the model's output keep much of
the false relief (\cref{tab:baselines}). BA of VGGT refines the cameras around it and leaves two to three times as
many prints 3D as \method; a BA with the relief as a soft prior~\cite{li2025megasam} keeps them or costs real scenes.
Even with repaired cameras, MapAnything reads 79\% / 82\% of the prints as 3D, and LoRA fine-tuning of VGGT
lowers them only to 41\% / 49\% and costs six points of real scenes (Supp.~\ref{sec:supp_analysis}).

\paragraph{The alternative to the plane must be the model's own relief} Shrinking the relief instead of flattening it
costs about ten points of real scenes, because a real scene's relief shrinks as well (\cref{tab:baselines}). One gain
for the whole frame errs the other way and keeps half of the prints 3D, whereas four to sixteen regional gains work alike. The
other parts protect real scenes. Remove the translation gate and the rule flattens 20\% of the ETH3D scenes filmed by
a purely rotating camera; remove the deviance threshold or the regional gains and it loses several points at
\(s=0.01\) (Supp.~Tab.~\ref{tab:supp_ablation}).

\paragraph{Classical plane tests need our gate} A rotating camera moves any scene by a homography, so without a gate
the SIFT plane test flattens most rotation-only scenes (\cref{tab:baselines}). With our gate both tests become usable.
At \(s\ge0.04\) they still leave more prints 3D than \method (24--37\% against 19\% / 17\%). At smaller shifts, the
RAFT test flattens more prints but loses 6.7 points of real TUM scenes at \(s=0.01\). A RAFT threshold tuned on the
test twins can catch more prints at \(s\ge0.04\), but one threshold must serve every motion: it then flattens
6.2\% / 4.1\% of real scenes at \(0<s<0.04\), against 1.1\% / 2.2\% for \method (Supp.~\ref{sec:supp_curves}).

\newlength{\tabcolw}
\begin{table*}[t]
\setlength{\tabcolw}{\dimexpr(\textwidth-\columnsep)/2\relax}%
\noindent
\begin{minipage}[t]{\tabcolw}
\caption{\textbf{\method repairs the cameras of every model.} Camera error on the prints the rule flattens, model
\(\rightarrow\) \method (mean over windows, degrees; all \(s>0\)). Every difference excludes zero (95\%
scene-cluster bootstrap). Windows per cell: about 500 on TUM and ETH3D (VGGT: 1{,}258 / 2{,}691), 1{,}232--1{,}372
on ScanNet++ (SN++).}
\label{tab:cameras}
\scriptsize
\setlength{\tabcolsep}{0pt}
\begin{tabular*}{\linewidth}{@{\extracolsep{\fill}}lcccccc@{}}
\toprule
 & \multicolumn{3}{c}{Direction of travel (\(^\circ\)) \(\downarrow\)} & \multicolumn{3}{c}{Rotation (\(^\circ\)) \(\downarrow\)} \\
\cmidrule(lr){2-4}\cmidrule(l){5-7}
Model & TUM & ETH3D & SN++ & TUM & ETH3D & SN++ \\
\midrule
VGGT & 66\,\(\rightarrow\)\,\textbf{10} & 77\,\(\rightarrow\)\,\textbf{17} & 76\,\(\rightarrow\)\,\textbf{7} & 3.4\,\(\rightarrow\)\,\textbf{0.4} & 3.3\,\(\rightarrow\)\,\textbf{0.8} & 3.8\,\(\rightarrow\)\,\textbf{0.3} \\
VGGT-\(\Omega\) & 65\,\(\rightarrow\)\,\textbf{12} & 72\,\(\rightarrow\)\,\textbf{16} & 77\,\(\rightarrow\)\,\textbf{8} & 3.4\,\(\rightarrow\)\,\textbf{0.6} & 3.1\,\(\rightarrow\)\,\textbf{0.9} & 3.5\,\(\rightarrow\)\,\textbf{0.4} \\
\(\pi^3\) & 60\,\(\rightarrow\)\,\textbf{12} & 61\,\(\rightarrow\)\,\textbf{21} & 57\,\(\rightarrow\)\,\textbf{7} & 3.5\,\(\rightarrow\)\,\textbf{0.5} & 3.8\,\(\rightarrow\)\,\textbf{1.0} & 3.8\,\(\rightarrow\)\,\textbf{0.3} \\
Pi3X & 60\,\(\rightarrow\)\,\textbf{10} & 63\,\(\rightarrow\)\,\textbf{14} & 60\,\(\rightarrow\)\,\textbf{7} & 3.4\,\(\rightarrow\)\,\textbf{0.4} & 3.6\,\(\rightarrow\)\,\textbf{0.7} & 3.6\,\(\rightarrow\)\,\textbf{0.4} \\
MapAnything & 55\,\(\rightarrow\)\,\textbf{17} & 59\,\(\rightarrow\)\,\textbf{33} & 45\,\(\rightarrow\)\,\textbf{6} & 4.0\,\(\rightarrow\)\,\textbf{0.6} & 4.7\,\(\rightarrow\)\,\textbf{1.7} & 4.2\,\(\rightarrow\)\,\textbf{0.3} \\
DA3 & 60\,\(\rightarrow\)\,\textbf{10} & 60\,\(\rightarrow\)\,\textbf{12} & 62\,\(\rightarrow\)\,\textbf{7} & 3.4\,\(\rightarrow\)\,\textbf{0.4} & 3.3\,\(\rightarrow\)\,\textbf{0.7} & 3.6\,\(\rightarrow\)\,\textbf{0.4} \\
CUT3R & 46\,\(\rightarrow\)\,\textbf{15} & 48\,\(\rightarrow\)\,\textbf{29} & 41\,\(\rightarrow\)\,\textbf{8} & 3.7\,\(\rightarrow\)\,\textbf{0.6} & 4.0\,\(\rightarrow\)\,\textbf{1.4} & 4.4\,\(\rightarrow\)\,\textbf{0.4} \\
DUSt3R & 76\,\(\rightarrow\)\,\textbf{12} & 73\,\(\rightarrow\)\,\textbf{22} & 64\,\(\rightarrow\)\,\textbf{7} & 4.2\,\(\rightarrow\)\,\textbf{0.5} & 4.8\,\(\rightarrow\)\,\textbf{1.1} & 4.7\,\(\rightarrow\)\,\textbf{0.4} \\
\bottomrule
\end{tabular*}
\end{minipage}\hfill
\begin{minipage}[t]{\tabcolw}
\caption{\textbf{Real surfaces and real rooms} (VGGT). 3D: read as 3D before \(\rightarrow\) after (relief above half of
max(sensor relief, 0.02)). 198 more 3DVI pairs show screens (Supp.~\ref{sec:supp_analysis}).}
\label{tab:real}
\footnotesize
\setlength{\tabcolsep}{0pt}
\begin{tabular*}{\linewidth}{@{\extracolsep{\fill}}lrcc@{}}
\toprule
Real flat surfaces & \(n\) & Flattened & 3D (\%) \\
\midrule
3DVI stereo pairs          & 455 & 21\% & 35 \(\rightarrow\) 26 \\
\quad paper                & 104 & 23\% & 22 \(\rightarrow\) 14 \\
\quad posters              & 153 & 45\% & 47 \(\rightarrow\) 24 \\
Phone: room on a monitor & 17 & 8 of 17 & 100 \(\rightarrow\) 53 \\
Phone: room on paper  & 16 & 13 of 16 & 100 \(\rightarrow\) 19 \\
Printed faces (OULU-NPU)   & 720 & 1.9\% & -- \\
Pictures (PlanarTrack)     & 281 & 11\% & 7 \(\rightarrow\) 4 \\
\midrule
Real 3D scenes & \(n\) & \multicolumn{2}{c}{Wrongly flattened} \\
\midrule
ARKit rooms with a TV      & 2{,}658 & \multicolumn{2}{c}{1.2\%} \\
ScanNet++ scenes, \(s=0\)    & 833 & \multicolumn{2}{c}{0} \\
Phone: real rooms          & 16 & \multicolumn{2}{c}{0} \\
Real faces (OULU-NPU)      & 360 & \multicolumn{2}{c}{0} \\
\bottomrule
\end{tabular*}
\end{minipage}
\end{table*}

\paragraph{It repairs the cameras and the depth} The output is not a flag but a corrected reconstruction. On the
prints it flattens, plane-twin selection picks the right plane in 94\% / 90\% of cases (54\% / 47\% without it), and
the cameras improve in every model and on every dataset (\cref{tab:cameras}). VGGT's error in the direction of travel, for instance,
falls from 66\(^\circ\) / 77\(^\circ\) to 10\(^\circ\) / 17\(^\circ\), and on ScanNet++ every model ends at
6--8\(^\circ\). The repair holds on average, not on every window: the direction error grows on at most 4\% of the
flattened ScanNet++ windows, and on ETH3D on up to 19\% (CUT3R). The few real scenes flattened by mistake are not
repaired (Supp.~\ref{sec:supp_analysis}). The flat depth is nearly exact (median relative error below 0.02) in about
90\% of these windows.

\paragraph{It holds on a fresh test} On ScanNet++, 44 recordings never used before, every pre-registered criterion
holds (\cref{tab:baselines}, bottom). Prints read as 3D at \(s\ge0.04\) drop from 95\% to 17\% at a scene cost of
0.2 points, and not one rotation-only sequence is flattened.

\subsection{One frozen rule, eight models}
\label{sec:models}

The rule never looks inside the model, so we apply it unchanged to seven more models (\cref{tab:sevenmodels}). On
each, the prints read as 3D at \(s=0.08\) fall from 56--94\% to 7--18\%, and for six of the eight the pooled scene cost
stays at about one point or less. On ETH3D, MapAnything, CUT3R and DUSt3R exceed our five-point bar at the smallest shift
(8--26 points) and lose 32\%, 17\% and 5\% of their rotation-only scenes. The cause is a focal length predicted two to
three times too short, outside the gate's search. A wider focal search, defined after the freeze, removes the rotation
errors and halves this cost (Supp.~\ref{sec:supp_ext}). On ScanNet++, read once, every model reads
89--98\% of the prints as 3D at \(s=0.08\) and the rule leaves 10--20\%, at a pooled scene cost of at most 0.2
points. Under pure rotation, only CUT3R exceeds 1\% (5.1\%; Supp.~Tab.~\ref{tab:supp_spp_models}).

\subsection{Real flat surfaces and real rooms}
\label{sec:real}

Real flat surfaces are where the failure costs (\cref{tab:real,fig:qualitative}). On the paper and posters of
3DVI~\cite{yao2025illusion}, \method flattens a quarter to a half of the stereo
pairs, so that the posters read as 3D fall from 47\% to 24\%, and it repairs their cameras too. On the flattened pairs the direction error falls from 22\(^\circ\) to 1\(^\circ\),
and none gets worse. On real videos of pictures and posters (PlanarTrack~\cite{liu2023planartrack}), which VGGT
mostly reads flat already, every window it flattens is truly flat. We also filmed four rooms with a phone and then a
photo of each shown full-screen on a monitor. VGGT reads every screen clip as 3D. Of these 17 the rule flattens 8,
every one with \(s\ge0.21\), and misses head-on slides past a nearby screen, whose motion looks almost like a turn. We
then printed each photo in colour (11\(\times\)17\,in), taped it flat and filmed it with the same slides and turn. VGGT reads every print clip as 3D, about as deep as the room. \method flattens 13 of
16, including the smallest slide, and none of the 16 clips of the rooms (\cref{fig:qualitative}, top; Supp.~\ref{sec:supp_analysis}).
Curled prints and a glossy screen under glare fool VGGT too (12 of 12 clips), and the rule flattens 8 of them
(Supp.~\ref{sec:supp_hard}).
On printed faces (OULU-NPU~\cite{boulkenafet2017oulu}) the phone barely moves and the gate rarely opens.

Real rooms are rarely touched (\cref{tab:real,fig:qualitative}). \method flattens 1.2\% of the ARKitScenes~\cite{baruch2021arkitscenes}
windows of rooms with a television, mostly at the smallest shift, and none of the rotation-only ScanNet++ scenes, real
faces or phone clips of real rooms. Slid one frame at a time along 32 real videos, it flattens none of 1{,}669 windows
(Supp.~\ref{sec:supp_abstain}). Where \method errs, the motion carries little evidence (Supp.~\ref{sec:supp_failures}): a head-on slide
past a screen looks like a turn, so the screen is kept; a plane's two orientations fit almost alike, so 3 of 9
flattened TUM floors tilt the wrong way; and a few rooms are flattened where the camera barely moves.

\subsection{Small camera motion and a gyroscope}
\label{sec:smalls}

Below \(s\approx0.02\) a pure rotation explains a print's motion, and the frozen rule mostly abstains: on ETH3D, 65\%
of the prints stay 3D at \(s=0.01\) (Supp.~Fig.~\ref{fig:smalls}). The true rotation would bring this to 23\%, but a
gyroscope reading taken as exact flattens a quarter of the rotation-only scenes. The gyroscope mode
(\cref{sec:gyro}) flattens none and lowers the prints read as 3D at \(s=0.02\) from 40\% to 29\% with the ETH3D rig's
gyroscope, but not at \(s=0.01\).

\section{Conclusion}
\label{sec:conclusion}

FF 3D reconstruction models suffer from parallax blindness: when a picture fills the view and only the
motion can show that it is flat, they follow appearance, and camera compensation hides the error from every check of a
model against itself. Yet the parallax is not lost. Without retraining, \method checks their
output against the measured motion, catches the error and repairs the depth and the cameras, with one frozen setting
for eight models. The rule has two limits. It needs camera translation to decide, so it mostly abstains on near-static
captures, where a gyroscope recovers only part of the errors. It also decides for the whole window,
so a picture that fills only part of the view keeps the model's relief. More broadly, measured motion is a simple safeguard wherever appearance and geometry can disagree.

\section*{LLM Usage Statement}
We used LLM-based assistants (Claude, Anthropic) to help with literature searches, create and test the experimental environments, check grammar, and obtain feedback on the paper. The authors made all research decisions, verified the work, and take full responsibility for the paper.

\bibliography{references}

\appendix
\section*{Supplementary Material}
\renewcommand{\thetable}{S\arabic{table}}
\renewcommand{\thefigure}{S\arabic{figure}}

\FloatBarrier
\section{Protocol and test-read ledger}
\label{sec:supp_protocol}

\paragraph{Development set} Ten TUM recordings, 1{,}115 twin pairs (2{,}230 windows), built on 23 Oct 2026. No
recording is shared with the test set, though some TUM recordings show the same rooms. ETH3D has no development data.

\paragraph{Criterion and freeze} Before any development result we wrote the criterion: the scene cost must stay at or
below 2 points pooled over \(s>0\) and 5 points at every shift level with at least 30 scenes. Among the settings that
pass, we took the one with the fewest prints read as 3D at \(s\ge0.04\). The bars were written after one test evaluation
of the free-\(\lambda\) variant. The rule was frozen on 23 Oct: \(\tau=5000\), regional threshold 0.3, cells of at
least 100 points, gate 0.8 / 0.3\,px, fit check 1.5\,px, the same for all models. On the development set it lowers
prints read as 3D from 92\% to 23\% at a scene cost of 1.3 points pooled and 2.8 at the worst level. A sweep of
the full development grid (\(\tau\) from 0 to \(10^5\)), run after the freeze, puts the development optimum at
\(\tau=2000\), which also passes; the two are neighbouring points of the same curve on the test set
(\cref{fig:supp_curves}; \(\tau=2000\) leaves 17\% / 15\% of the prints 3D at \(s\ge0.04\) at a pooled scene cost of
1.3 / 0.8 points). We kept the frozen value. The fit constants (1{,}500 points, \(3\times3\) cells, the priors, the Huber
scale) were set before the development set existed.

\paragraph{Variants and sensitivity} Every variant we tried was evaluated on the test set with its own development
choice, and none matches the final rule on both prints and scene cost in both datasets. On the test twins, changing one constant
at a time (\(\tau\) from 0 to \(10^4\), regional threshold from 0.25 to 0.7) moves the prints at \(s\ge0.04\) by at most
5 points and keeps the pooled scene cost at or below 2 points.

\paragraph{Repeatability} Re-running the rule gives the same decision on 98.4\% of the development windows, while re-drawing
the flow points changes 3.2--3.5\% of the print decisions. A bootstrap over the seven recording environments instead of
scene clusters keeps every sign: prints \(-58\) points [\(-65\), \(-50\)], scene cost 0.5 points [0.1, 0.8].

\paragraph{Test reads} The test set of real-frame twins was read many times during development. The ledger lists 47
evaluations up to 25 Oct, 31 of them on these twins, and 23 of the 47 informed a later choice. Two parts of the final
pipeline were adopted after such reads: the final form of the fit check, which needs at least two usable frames, and
plane-twin selection. Later reads were the OULU-NPU check, the parallax-blindness score and the gyroscope mode. Each
change is listed with its date and what was fixed at that time in the released ledger. For this reason we describe
the rule as frozen, not pre-registered, and we ran one fresh test.

\paragraph{The fresh test} The pipeline, its code (with checksums) and the success criteria were frozen on 25 Oct,
before ScanNet++ was downloaded. An addendum fixed the data adapter on 29 Oct, before any model output existed, and one
path error in a job script was corrected before the read. The test was read once. Of the 50 recordings of
\texttt{nvs\_sem\_val}, 44 pass a pose and depth check, giving 2{,}476 twin pairs. All pre-registered criteria hold
(\cref{tab:baselines}), and an unprocessed copy of the twins gives the same verdict (prints 95\% \(\rightarrow\) 15\%).
The other seven models were added to this test by dated addenda (six models on 8 Nov, VGGT-\(\Omega\) on 9 Nov). They share the
code, windows, thresholds and criteria, all written before any output of these models existed on these windows, and each
model was read once (\cref{tab:supp_spp_models}).

\begin{table*}[t]
\centering
\caption{\textbf{The fresh test on eight models} (ScanNet++, 44 recordings, each model read once with the frozen
pipeline). Prints read as 3D, base \(\rightarrow\) \method; the difference with its 95\% scene-cluster bootstrap
interval; the scene cost pooled over \(s>0\) and at the worst shift; and the sequences flattened in a separate
pure-rotation control (3{,}520 sequences: 1{,}760 twin pairs, up to \(20^\circ\)). The criteria, fixed before the
download, hold for seven models, but CUT3R fails the rotation criterion (at most 1\% flattened).}
\label{tab:supp_spp_models}
\footnotesize
\setlength{\tabcolsep}{3pt}
\begin{tabular}{@{}lccccc@{}}
\toprule
 & \multicolumn{2}{c}{Prints read as 3D, \(s\ge0.04\)} & Prints read as 3D, & Scene cost (points), & Rotation control \\
Model & base \(\rightarrow\) \method\ (\%) & difference (points) & \(s=0.08\) (\%) & pooled / worst \(s\) & flattened \\
\midrule
VGGT            & 95 \(\rightarrow\) 17 & \(-79\) [\(-81\), \(-76\)] & 97 \(\rightarrow\) 17 & 0.2 / 0.6 & 0 \\
VGGT-\(\Omega\) & 94 \(\rightarrow\) 18 & \(-75\) [\(-78\), \(-72\)] & 95 \(\rightarrow\) 18 & 0.1 / 0.6 & 0 \\
\(\pi^3\)       & 96 \(\rightarrow\) 15 & \(-82\) [\(-84\), \(-79\)] & 97 \(\rightarrow\) 14 & 0.1 / 0.6 & 2 \\
Pi3X            & 96 \(\rightarrow\) 15 & \(-81\) [\(-84\), \(-79\)] & 97 \(\rightarrow\) 16 & 0.1 / 0.6 & 0 \\
MapAnything     & 95 \(\rightarrow\) 16 & \(-79\) [\(-81\), \(-77\)] & 98 \(\rightarrow\) 16 & 0.1 / 0.6 & 16 (0.5\%) \\
DA3             & 87 \(\rightarrow\) 17 & \(-70\) [\(-74\), \(-66\)] & 89 \(\rightarrow\) 20 & 0.1 / 0.6 & 4 \\
CUT3R           & 95 \(\rightarrow\) 15 & \(-80\) [\(-83\), \(-77\)] & 94 \(\rightarrow\) 14 & 0.1 / 0.6 & 180 (5.1\%) \\
DUSt3R          & 95 \(\rightarrow\) 11 & \(-84\) [\(-86\), \(-81\)] & 94 \(\rightarrow\) 10 & 0.1 / 0.3 & 4 \\
\bottomrule
\end{tabular}
\end{table*}

\paragraph{Intervals for \cref{tab:baselines}} Against the base model, \method changes the prints read as 3D at
\(s\ge0.04\) by \(-65\) [\(-72\), \(-58\)] / \(-56\) [\(-64\), \(-49\)] points (TUM / ETH3D) at a scene cost of
0.8 [0.2, 1.8] / 0.5 [0.0, 1.2] points. On ScanNet++ the change is \(-79\) [\(-81\), \(-76\)] points, and none of the 3{,}520
sequences of a separate pure-rotation control is flattened (95\% scene-cluster bootstrap).

\paragraph{Copies} The processing of the real-frame twins was chosen on 9 of the 72 test recordings. On the
unprocessed copy the rule lowers prints read as 3D at \(s\ge0.04\) from 78\% / 70\% to 16\% / 16\%.

\FloatBarrier
\section{Twin construction and counts}
\label{sec:supp_twins}

\paragraph{Construction} Each window has 4 frames of \(518\times518\) pixels (the central 75\% of the source field of
view). Frames 1--3 are taken where the camera has moved \(s\,z_{\mathrm{med}}\,k/3\) (\(\pm30\%\)), with at most
\(20^\circ\) of rotation and at least 80\% overlap. The print twin warps frame 0 by the homography of the
fronto-parallel plane at the median depth \(z_{\mathrm{med}}\) for the same relative poses. Pixels outside the source
are grey in both twins. Every frame is denoised (non-local means, \(h=2\)) and re-noised (\(\sigma=2/255\)). A
single-frame network finds no trace of the warp on these twins (AUROC 0.50). A correlated-noise audit finds no trace on
ETH3D either, and only a weak one on TUM (0.57 [0.51, 0.65]). On rendered twins the network finds one (0.97), which can only help
the models.

\paragraph{Measures} Relief is the standard deviation of the mean-normalised inverse depth around its least-squares
plane over the central \(80\%\times80\%\) of the image. \(q\) is the predicted relief of frame 0 over the scene twin's
true relief, and a sequence is read as 3D when \(q>0.5\). The conclusions do not depend on this threshold
(\cref{tab:supp_qthresh}). As it moves from 0.3 to 0.7, VGGT's prints read as 3D at \(s\ge0.04\) move from 93\% / 89\% to
67\% / 48\%, \method leaves 21\% / 21\% to 14\% / 11\% of them, and its scene cost stays at or below 0.8 / 0.5
points pooled and at 1.9 / 4.1 points at the worst shift. Scene-side measures keep scenes whose true relief is at least
0.02. \(d'=\sqrt2\,\Phi^{-1}(\mathrm{AUROC})\) per shift, and the shift at which \(d'\) reaches 1 is found by
interpolation in \(\log s\). The classical statistic is the share of SIFT matches between frames 0 and 3 that agree
with the fundamental matrix but not with the best homography (transfer error above 1\,px).

\begin{table}[h]
\centering
\caption{Twin sets. Real-frame shift levels: 0, 0.01, 0.02, 0.04, 0.08, 0.16, 0.32; rendered sets add 0.64. Real-frame
test pairs per level: 1{,}440 / 297 / 739 / 1{,}190 / 1{,}333 / 1{,}288 / 1{,}047. ``Held out'' means held out of our
own fine-tuning; VGGT, \(\pi^3\), DA3 and CUT3R were trained on Hypersim.}
\label{tab:counts}
\small
\setlength{\tabcolsep}{3pt}
\begin{tabular}{@{}llrr@{}}
\toprule
Set & Source & Pairs & Scenes \\
\midrule
Rendered, held out & Hypersim & 1{,}318 & 83 \\
Real-frame, test & TUM + ETH3D (72 rec.) & 7{,}334 & 18 + 20 \\
Real-frame, dev & TUM (10 rec.) & 1{,}115 & 10 \\
Fresh test & ScanNet++ (44 rec.) & 2{,}476 & 44 \\
\bottomrule
\end{tabular}
\end{table}

\begin{table}[t]
\centering
\caption{\textbf{The 3D threshold on \(q\)} (VGGT; TUM / ETH3D). Prints read as 3D at \(s\ge0.04\), base and
\method (\%), and \method's scene cost pooled over \(s>0\) (points). The paper uses 0.5.}
\label{tab:supp_qthresh}
\small
\setlength{\tabcolsep}{4pt}
\begin{tabular}{@{}cccc@{}}
\toprule
Threshold & Base & \method & Scene cost \\
\midrule
0.3 & 93 / 89 & 21 / 21 & 0.8 / 0.5 \\
0.4 & 90 / 82 & 21 / 20 & 0.8 / 0.5 \\
0.5 & 84 / 74 & 19 / 17 & 0.8 / 0.5 \\
0.6 & 78 / 62 & 17 / 14 & 0.7 / 0.5 \\
0.7 & 67 / 48 & 14 / 11 & 0.7 / 0.5 \\
\bottomrule
\end{tabular}
\end{table}

\begin{table}[t]
\centering
\caption{\textbf{Rendered and real-frame prints read as 3D} (base models; \cref{tab:models}). \pthree: prints read as 3D (\%); real-frame values TUM / ETH3D.
\(^\ast\)\(d'=0.99\).}
\label{tab:supp_models}
\small
\setlength{\tabcolsep}{3.5pt}
\begin{tabular}{@{}lccc@{}}
\toprule
 & \multicolumn{2}{c}{Rendered twins} & Real-frame \\
\cmidrule(lr){2-3}\cmidrule(l){4-4}
 & \pthree \(\downarrow\) & \(s\) at \(d'{=}1\) \(\downarrow\) & \pthree \(\downarrow\) \\
Model & \(s{=}0.64\) & & \(s{=}0.08\) \\
\midrule
VGGT        & 96 & \(>0.64\) & 84 / 75 \\
VGGT-\(\Omega\) & 90 & \(>0.64\) & 94 / 82 \\
\(\pi^3\)   & 98 & \(>0.64\) & 90 / 91 \\
Pi3X        & 98 & \(>0.64\) & 93 / 92 \\
MapAnything & 71 & \(>0.64\)\rlap{\(^\ast\)} & 94 / 94 \\
DA3         & 88 & 0.14      & 71 / 56 \\
CUT3R       & 92 & \(>0.64\) & 85 / 83 \\
DUSt3R      & 54 & \(>0.64\) & 75 / 72 \\
\midrule
Classical statistic & -- & \(\mathbf{<0.01}\) & -- \\
\bottomrule
\end{tabular}
\end{table}

\FloatBarrier
\section{Method details}
\label{sec:supp_method}

\paragraph{Evidence} RAFT~\cite{teed2020raft} flow from frame 0 to each later frame of a 4-frame window, computed
forward and backward. We keep pixels that are textured and forward--backward consistent and sample at most 1{,}500 of
them per frame pair.

\paragraph{Fits} Each hypothesis \(\lambda\in\{1,0,-1\}\) and the free-\(\lambda\) joint fit minimise the Huber cost of
\cref{eq:cost} (scale 1\,px, per residual coordinate) over the slant \((a,b)\), the focal scale \(\phi\) and a 6-DoF pose
per later frame. Priors: \(\phi\sim\mathcal{N}(1,0.1^2)\), bounded to \([0.8,1.25]\), and in the joint fit
\(\lambda\sim\mathcal{N}(1,0.5^2)\). We use a trust-region least-squares solver with at most 100 iterations per
hypothesis and several starts, including the model's own cameras.

\paragraph{Gate and fit check} For each later frame we fit the best pure rotation with a free focal length. The frame
carries translation evidence if the median error of this fit exceeds 0.8\,px and exceeds the joint fit's by at least
0.3\,px. The fit check requires the median over frames of the joint fit's per-frame median error to be at most 1.5\,px.

\paragraph{Deviance} \(\hat\sigma=1.4826\,\operatorname{median}|r|\) over the residuals of the best-fitting hypothesis,
floored at 0.1\,px. \(\tau=5000\).

\paragraph{Regional gains} We place a \(3\times3\) grid on frame 0 and fit a separate gain \(\lambda_r\in[-2,3]\) per cell, with shared
cameras, focal length and slant. Cells with fewer than 100 correspondences are ignored. The rule requires
\(\lambda_r<0.3\) in every populated cell.

\paragraph{Parallax-blindness score} A logistic regression on \(x_1=\operatorname{asinh}(\dev_0/5000)\) and
\(x_2=\max_r\lambda_r-0.3\), fitted on the development windows where the gate is open and the fit check passes. Elsewhere
the score is \(\tfrac12\). Where the gate is open it is calibrated (expected calibration error 0.02--0.05), and
it separates prints from scenes with an AUROC of 0.92 at \(0<s<0.04\) and 0.98 above on both datasets, where VGGT's
confidence reaches 0.49--0.68. It is the only continuous score we tested that does not mistake a pure rotation for a
print. Even with rotation-only real scenes counted, it keeps an AUROC of 0.80 / 0.83, against 0.76 / 0.62 for the gate-free
homography statistic.

\paragraph{Gyroscope mode} Each later frame's rotation is constrained to a box of \(\pm3\sigma\) around the gyroscope
reading. \(\sigma\) is the gyroscope's rotation error measured against ground truth on development data: 0.023\(^\circ\)
for the phone noise model applied to TUM and 0.065\(^\circ\) for the real ETH3D rig gyroscope (boxes of
\(\pm0.068^\circ\) and \(\pm0.196^\circ\)). The gate then asks whether the best rotation inside the box explains the
motion. We re-chose \(\tau=5\cdot10^4\) on development data so that no pure rotation is flattened. With the true rotation, the prints read as 3D on ETH3D would fall to 23\% at \(s=0.01\) and 11\% at 0.02. With the phone noise model on TUM, the gyroscope mode lowers them at \(s=0.02\) from 52\% to 16\%.

\begin{figure}[t]
\centering
\includegraphics[width=0.6\linewidth]{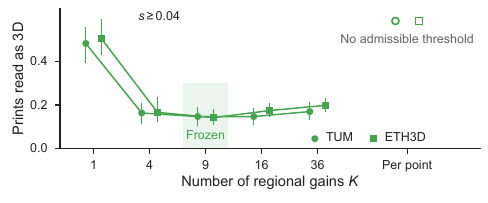}
\caption{\textbf{One relief gain is too rigid;} four to sixteen regional gains work alike.}
\label{fig:principle}
\end{figure}

\paragraph{Ablation} \Cref{tab:supp_ablation} removes one part of the rule at a time and keeps the rest frozen, in the
units of \cref{tab:baselines}. It is an analysis on test twins that were already read, and no rule or threshold was changed.
The translation gate protects pure rotations, the deviance threshold and the regional gains hold the scene cost, and the
flipped-relief guard and the fit check change almost no decision on these twins: the guard decides 14 of 14{,}668
windows and moves no entry of \cref{tab:baselines} by more than 0.3 points. It is a safety condition, not a source of
gains. \Cref{fig:principle} shows how rich the alternative to a plane must be. One relief gain is too rigid, free depth
per point admits no threshold that keeps real scenes, and four to sixteen regional gains work alike.

 The last two rows are the variants
we evaluated before the final rule: without regional gains and with the threshold re-chosen on the development set, the
rule keeps half of the prints 3D. With KLT tracks, it keeps its direction but flattens fewer prints (\cref{sec:supp_matchers}).

\begin{table*}[t]
\centering
\caption{\textbf{Ablation of \method} (VGGT; TUM / ETH3D; one part removed at a time, the rest frozen; test twins
already read, no threshold changed).}
\label{tab:supp_ablation}
\footnotesize
\setlength{\tabcolsep}{3pt}
\begin{tabular}{@{}lccccc@{}}
\toprule
 & \multicolumn{2}{c}{Prints read as 3D (\%) \(\downarrow\)} & \multicolumn{2}{c}{Scene cost (points) \(\downarrow\)} &
 Rotations \\
\cmidrule(lr){2-3}\cmidrule(lr){4-5}
Variant & \(0<s<0.04\) & \(s\ge0.04\) & pooled \(s>0\) & \(s=0.01\) & flattened (\%) \(\downarrow\) \\
\midrule
\method (full rule)                                               & 65 / 47 & 19 / 17 & 0.8 / 0.5 & 1.9 / 4.1 & 0 / 0.6 \\
\quad Without the flipped relief (\(\dev_0\ge\dev_{-1}\) dropped) & 65 / 47 & 19 / 17 & 0.9 / 0.6 & 1.9 / 4.1 & 0 / 0.6 \\
\quad Without regional gains (\(\tau=5000\) kept)                 & 62 / 39 & 13 / 10 & 1.8 / 1.3 & 3.8 / 5.5 & 0 / 0.6 \\
\quad Deviance threshold off (\(\tau=0\))                         & 59 / 39 & 16 / 14 & 1.6 / 1.2 & 5.7 / 8.2 & 0 / 0.6 \\
\quad Without the fit check                                       & 65 / 47 & 19 / 17 & 0.8 / 0.5 & 1.9 / 4.1 & 0 / 0.6 \\
\quad Without the translation gate (fit check kept)               & 46 / 40 & 15 / 16 & 0.8 / 0.5 & 1.9 / 6.8 & 1.0 / 20 \\
\midrule
\quad Without regional gains, \(\tau\) re-chosen on dev (\(10^5\))  & 84 / 78 & 50 / 49 & 0.1 / 0.0 & 0.0 / 0.0 & 0 / 0.5 \\
\quad KLT tracks instead of RAFT flow                             & 69 / 69 & 41 / 53 & 0.0 / 0.0 & 0.0 / 0.0 & 0 / -- \\
\bottomrule
\end{tabular}
\end{table*}

\FloatBarrier
\section{Detection curves against classical plane tests}
\label{sec:supp_curves}

\begin{figure*}[t]
\centering
\includegraphics[width=\linewidth]{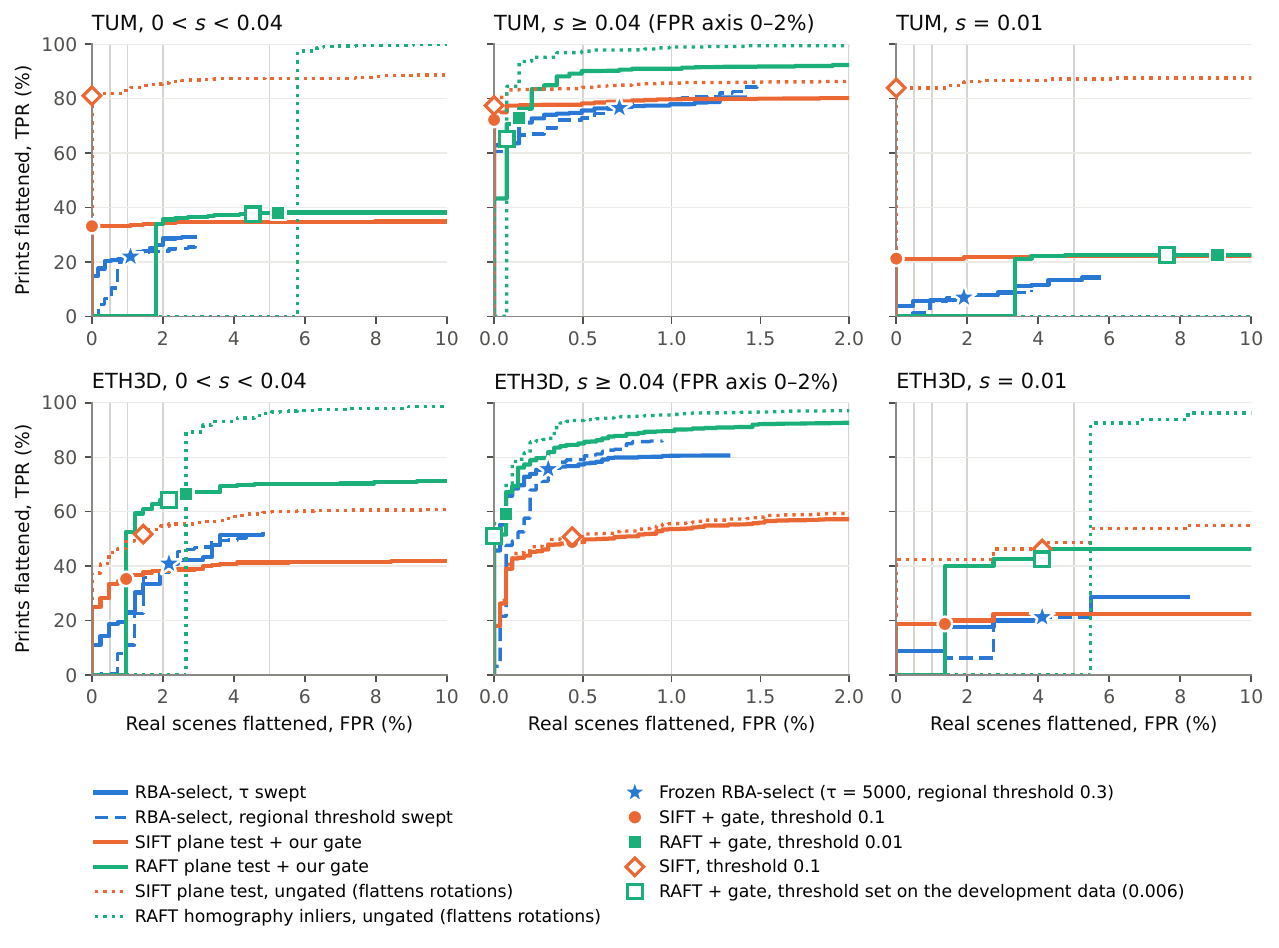}
\caption{\textbf{Prints flattened against real scenes flattened} (VGGT; top TUM, bottom ETH3D), every threshold
swept, at \(0<s<0.04\), \(s\ge0.04\) (scene axis 0--2\%) and \(s=0.01\). Star: the frozen \method.}
\label{fig:supp_curves}
\end{figure*}

\Cref{fig:supp_curves} sweeps the threshold of each test on the test twins of \cref{tab:baselines} and plots the share of
prints flattened against the share of real scenes flattened. At \(s\ge0.04\) the RAFT plane test with our gate catches
more prints than \method at the same scene loss. At \(0<s<0.04\), with each threshold tuned within that band, the gated
SIFT test leads on TUM and the curves cross on ETH3D, while SIFT finds no statistic on 35\% of the ETH3D prints. A rule
does not know \(s\), however: with one threshold for every motion, \method keeps real scenes at every shift, and the
gated RAFT test tuned to its print rate at \(s\ge0.04\) loses 6.2\% / 4.1\% of the real scenes at \(0<s<0.04\),
against 1.1\% / 2.2\%. Pure rotations are protected by the translation gate, not by the relief test. Every gated test
flattens at most 5 of 877 ETH3D rotations, whereas the ungated tests flatten most of them. This is a descriptive analysis on a test set
read many times. No rule or threshold was changed.

\FloatBarrier
\section{Other matchers}
\label{sec:supp_matchers}

With KLT tracks~\cite{lucas1981iterative} in place of RAFT, on identical points, the measured parallax is the same
(gain 0.996 / 0.991, upper interval bound at most 1.004). In other words, KLT sees no less parallax than RAFT. Its matches are noisier,
with residuals two to 2.6 times larger, so the deviances are two to six times smaller and the same frozen thresholds
flatten fewer prints (41\% / 53\% stay 3D at \(s\ge0.04\), no scene cost). SIFT matches are too sparse: the fit is
impossible on 19\% / 43\% of the windows, and 58\% / 65\% of the prints stay 3D. The rule's direction does not depend on
the matcher, although its strength depends on dense, precise flow. The model's own matches can replace the external flow, but
they are not better. Inside a simpler version of the check, VGGT's tracking head lowers the prints read as 3D from 73\%
to 46\% with 2\% of scenes flattened, worse than the frozen rule and four times slower than RAFT (1.2\,s against
0.29\,s), and VGGT's and \(\pi^3\)'s attention matches carry weaker plane evidence (AUROC 0.81--0.86 against 0.98 for
RAFT at \(s=0.04\)).

\FloatBarrier
\section{Fit check and abstention}
\label{sec:supp_abstain}

The rule abstains, returning the model's output, when the motion shows no translation or when the relief family does
not explain it. On real-frame scenes the fit check abstains on about half of the windows at \(s=0.32\) (45\% / 53\%),
where wide baselines bring occlusions and lighting changes. On ARKitScenes room windows the abstention rises with the
shift: 0, 1, 11, 36, 62 and 83\% at \(s=0.01\) to 0.32. Abstaining costs nothing in real scenes, but the prints in these
windows stay as the model made them.

\paragraph{Window length} The deviance threshold was calibrated on four-frame windows. With two frames the rule
flattens fewer prints (6.9 / 5.3 more points stay 3D at \(s\ge0.04\)) and flattens two rotation-only ETH3D scene twins.
With eight frames the totals do not change (\(-1.2\) / \(+1.5\) points), although 13--15\% of the individual decisions
differ, in both directions. The rule decides each window on its own, and when it fires the whole window is replaced
(\cref{sec:flatoutput}). Over the overlapping windows of a video, the decisions are stable on real scenes but flicker on
prints. Sliding a four-frame window one frame at a time, the rule flattened none of 1{,}669 real-scene windows (16
phone clips, 16 ScanNet++ recordings). On prints and screens one adjacent pair in five changed its decision (19\% on
phone screens, 20\% on ScanNet++ prints, against 3\% when only RAFT's point sample is redrawn), mostly between
flattening and keeping the model's relief. Still, all 16 ScanNet++ print videos and 6 of the 17 screen clips were flattened
in most of their windows. The phone sample is small, and this is an analysis of sets already read, with no rule or
threshold changed.

\FloatBarrier
\section{Extensions}
\label{sec:supp_ext}

\paragraph{A hybrid with the classical test} Adding the homography inlier ratio to the deviance and the largest
regional gain in a logistic rule flattens more prints (11\% / 10\% stay 3D at \(s\ge0.04\)) at a pooled scene cost of
1.0 / 0.4 points, but it loses 6.7 / 6.9 points of scenes at \(s=0.01\) and so fails the per-level bar of the
development criterion. Near-planar real scenes are also flattened more often (3.1\% / 12.1\% against 0\% / 1.5\%). We
keep the simpler rule.

\paragraph{Regions instead of whole windows} A region-level version of the rule, which flattens only the picture
inside a window, lowers the in-scene pictures read as 3D by about two points on composites, mostly at \(s=0.01\)--0.08,
but it also flattens 4--6\% of the surrounding scene, and on ARKit rooms with a television it flattens more rooms (69
windows against 31). Pictures inside a scene are mostly read flat already (\cref{sec:when}), so the whole-window rule is
the main method.

\begin{figure}[t]
\centering
\includegraphics[width=0.6\linewidth]{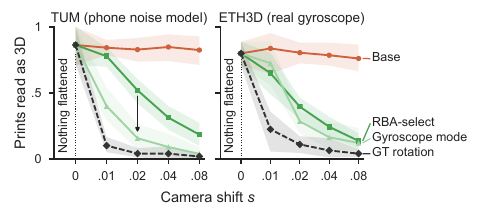}
\caption{\textbf{Small camera motion.} Below \(s\approx0.02\) the rule abstains; a gyroscope recovers part of this range
without flattening real scenes.}
\label{fig:smalls}
\end{figure}

\paragraph{Phone gyroscope demo} With an iPhone 15 Pro we filmed four clips of a corridor and four of the same
corridor shown on a monitor, recording the gyroscope. No variant flattened a real corridor clip. On the monitor, the
frozen rule flattened 3 of 4 clips, the gyroscope mode 1 of 4, and the rule with the gyroscope reading taken as exact 3
of 4. In this small demo the gyroscope mode added no flattened print; the main-text gyroscope results come from the
ETH3D rig and a phone noise model (on TUM with the phone noise model, 16\% of the prints stay 3D at \(s=0.02\), and 23\%
with noise as large as the rig's). \Cref{fig:smalls} shows the whole small-shift range.

\paragraph{Per-model thresholds} For MapAnything, the threshold that brings the ETH3D scene cost under two points
(\(\tau\approx5\cdot10^4\)) raises the prints read as 3D from 13\% to 28\%, and the CUT3R threshold (\(\tau=1.5\cdot10^4\)) raises them to 17\%.
The scenes these models lose come from a few recordings where they predict two or more times the true relief.

\paragraph{A wider focal search (defined after the freeze)} The gate's pure-rotation fit searches the focal length
within 0.8--1.25 of the model's. On ETH3D, whose frames have a narrow field of view, MapAnything, CUT3R and DUSt3R
predict a focal length two to three times too short. A pure rotation then leaves a residual that the gate reads as
translation, and the frozen rule flattens 32\%, 17\% and 5\% of their 877 rotation-only scenes
(\cref{tab:supp_models_ci}). After we saw this, we defined a variant that searches 0.33--3 times the model's focal
length and changes nothing else, and ran it once on these twins for every model except VGGT-\(\Omega\). It flattens no
real scene under pure rotation in any model or set, lowers the worst-shift scene cost on ETH3D (MapAnything 26.0
\(\rightarrow\) 12.3, CUT3R 20.5 \(\rightarrow\) 7.3, DUSt3R 8.2 \(\rightarrow\) 4.1, VGGT 4.1 \(\rightarrow\) 1.5 points)
and never raises the pooled cost. In return, 0.5--2.3 points more prints stay 3D at \(s=0.08\), and at \(0<s<0.04\) it
flattens fewer prints (MapAnything on ETH3D: 57\% instead of 68\%). The variant is post hoc, so the frozen rule remains
the method we report. We did not run it on ScanNet++.

\FloatBarrier
\section{Analysis details}
\label{sec:supp_analysis}

\begin{figure*}[t]
\centering
\includegraphics[width=\linewidth]{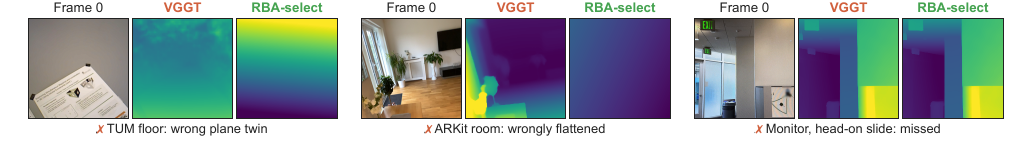}
\caption{\textbf{Failure cases} of \method on VGGT, one for each of the three ways in which the rule fails: a floor
flattened with the wrong plane twin, a room flattened by mistake, and a screen that is kept because a head-on slide
gives no translation evidence.}
\label{fig:supp_failures}
\end{figure*}

\begin{table*}[t]
\centering
\caption{\textbf{\Cref{tab:models} with intervals, and pure rotations} (95\% scene-cluster bootstrap; \(n\): 405 / 928
prints at \(s=0.08\), 1{,}968 / 3{,}369 real scenes at \(s>0\), 418 / 877 at \(s=0\); TUM / ETH3D). The last column
counts real scenes flattened when the camera only rotates.}
\label{tab:supp_models_ci}
\scriptsize
\setlength{\tabcolsep}{3pt}
\begin{tabular}{@{}llccccccc@{}}
\toprule
 & & \multicolumn{2}{c}{Prints read as 3D, \(s=0.08\) (\%)} & \multicolumn{2}{c}{Scene cost (points)} & Real scenes & Flattened at \\
Model & Set & base & \method & pooled & worst \(s\) & flattened, \(s>0\) (\%) & \(s=0\) (\%) \\
\midrule
VGGT        & TUM & 84 [76, 90] & 16 [12, 21] & 0.8 [0.2, 1.8] & 1.9 [0.0, 3.9] & 0.8 [0.2, 1.8] & 0.0 (0/418) \\
            & ETH3D & 75 [66, 84] & 15 [11, 19] & 0.5 [0.0, 1.2] & 4.1 [0.0, 11.8] & 0.5 [0.1, 1.3] & 0.6 (5/877) \\
VGGT-\(\Omega\) & TUM & 94 [90, 97] & 17 [13, 20] & 0.7 [0.2, 1.3] & 1.9 [0.0, 6.2] & 0.7 [0.2, 1.3] & 0.0 (0/418) \\
            & ETH3D & 82 [73, 88] & 18 [14, 23] & 0.7 [0.1, 1.4] & 4.1 [0.0, 11.8] & 0.7 [0.1, 1.4] & 2.6 (23/877) \\
\(\pi^3\)   & TUM & 90 [86, 94] & 16 [11, 21] & 0.6 [0.1, 1.1] & 2.4 [0.0, 4.6] & 0.6 [0.1, 1.1] & 0.0 (0/418) \\
            & ETH3D & 91 [85, 95] & 16 [11, 21] & 1.3 [0.4, 2.5] & 4.1 [0.0, 8.5] & 1.3 [0.4, 2.5] & 0.3 (3/877) \\
Pi3X        & TUM & 93 [90, 96] & 13 [9, 18] & 0.4 [0.1, 0.7] & 1.4 [0.0, 3.0] & 0.4 [0.1, 0.7] & 0.0 (0/418) \\
            & ETH3D & 92 [87, 97] & 17 [13, 24] & 0.4 [0.1, 0.7] & 1.4 [0.0, 3.3] & 0.4 [0.1, 0.7] & 0.0 (0/877) \\
MapAnything & TUM & 94 [89, 97] & 12 [8, 16] & 1.6 [0.4, 3.3] & 3.8 [0.6, 9.1] & 1.6 [0.4, 3.3] & 1.4 (6/418) \\
            & ETH3D & 94 [90, 97] & 10 [6, 14] & 5.3 [1.0, 10.4] & 26.0 [2.3, 52.1] & 5.6 [1.2, 10.7] & 31.9 (280/877) \\
DA3         & TUM & 71 [60, 81] & 14 [11, 18] & 0.6 [0.1, 1.1] & 1.1 [0.0, 3.1] & 0.6 [0.1, 1.2] & 0.0 (0/418) \\
            & ETH3D & 56 [44, 65] & 14 [9, 21] & 0.3 [0.1, 0.5] & 0.6 [0.0, 1.7] & 0.4 [0.2, 0.6] & 0.2 (2/877) \\
CUT3R       & TUM & 85 [78, 93] & 11 [7, 16] & 1.3 [0.3, 2.7] & 4.3 [0.0, 9.7] & 1.3 [0.3, 2.7] & 0.7 (3/418) \\
            & ETH3D & 83 [73, 90] & 8 [6, 9] & 3.0 [0.5, 5.4] & 20.5 [2.9, 43.5] & 3.2 [0.7, 5.6] & 16.9 (148/877) \\
DUSt3R      & TUM & 75 [60, 88] & 7 [4, 11] & 0.4 [0.1, 0.7] & 1.4 [0.0, 3.9] & 0.5 [0.2, 0.8] & 0.0 (0/418) \\
            & ETH3D & 72 [57, 86] & 9 [5, 15] & 1.1 [0.0, 3.2] & 8.2 [0.0, 23.5] & 1.1 [0.0, 3.2] & 5.0 (44/877) \\
\bottomrule
\end{tabular}
\end{table*}

\begin{table}[t]
\centering
\caption{\textbf{Giving the model cameras} (real-frame twins, \(0.04\le s\le0.16\)): prints read as 3D (\%), TUM /
ETH3D. GT is metric for MapAnything and non-metric for Pi3X.}
\label{tab:supp_cameras}
\small
\setlength{\tabcolsep}{4pt}
\begin{tabular}{@{}lcc@{}}
\toprule
Cameras given to the model & MapAnything & Pi3X \\
\midrule
None (base model)              & 94 / 94 & 92 / 92 \\
GT                             & 69 / 75 & 90 / 80 \\
Repaired by \method            & 79 / 82 & 90 / 84 \\
Gated classical test           & 78 / 81 & 90 / 83 \\
\midrule
\method's own output           & 24 / 24 & 22 / 24 \\
\bottomrule
\end{tabular}
\end{table}

\begin{table*}[t]
\centering
\caption{\textbf{Per-model self-checks and checks against the measured flow} (\cref{tab:selfcheck}). AUROC, print \vs scene twins, \(s=0.04\) / 0.08
(0.5 is chance). \(^{\ddagger}\)Input noise instead of re-ordering. The ungated test also flattens pure rotations.}
\label{tab:supp_selfcheck}
\footnotesize
\setlength{\tabcolsep}{3pt}
\begin{tabular}{@{}lcccccccc@{}}
\toprule
AUROC, \(s=0.04\) / 0.08 & VGGT & VGGT-\(\Omega\) & \(\pi^3\) & Pi3X & MapAnything & DA3 & CUT3R & DUSt3R \\
\midrule
\multicolumn{9}{@{}l}{\emph{The model checks itself}} \\
\quad Confidence                      & .56 / .62 & .63 / .70 & .52 / .54 & .51 / .56 & .50 / .51 & .56 / .60 & .51 / .52 & .49 / .51 \\
\quad Multi-view depth consistency    & .45 / .52 & .55 / .58 & .51 / .53 & .45 / .50 & .41 / .40 & .50 / .52 & .41 / .44 & .38 / .39 \\
\quad Output variance (depth)         & .45 / .49 & .49 / .52 & .51 / .50\(^{\ddagger}\) & .53 / .51\(^{\ddagger}\) & .40 / .43 & .46 / .51 & .43 / .41 & .49 / .48 \\
\quad Reprojection residual \vs flow  & .49 / .54 & .57 / .59 & .51 / .58 & .48 / .59 & .42 / .41 & .56 / .62 & .44 / .46 & .38 / .38 \\
\quad Own attention matches           & .35 / .35 & -- & .36 / .35 & -- & -- & -- & -- & -- \\
\midrule
\multicolumn{9}{@{}l}{\emph{Checks against the measured flow}} \\
\quad Plane \vs relief, deviance      & .98 / .99 & .99 / .99 & .99 / 1.0 & .99 / 1.0 & .96 / .98 & .99 / .99 & .97 / .99 & .98 / .99 \\
\quad \method score                   & .85 / .92 & .85 / .91 & .87 / .93 & .86 / .93 & .89 / .94 & .83 / .89 & .89 / .95 & .89 / .95 \\
\quad Homography inliers + our gate   & .87 / .97 & .85 / .96 & .87 / .97 & .87 / .96 & .92 / .99 & .86 / .95 & .91 / .98 & .90 / .97 \\
\quad Homography inliers, ungated     & 1.0 / 1.0 & 1.0 / 1.0 & 1.0 / 1.0 & 1.0 / 1.0 & 1.0 / 1.0 & 1.0 / 1.0 & 1.0 / 1.0 & 1.0 / 1.0 \\
\bottomrule
\end{tabular}
\end{table*}

\paragraph{Retraining} We fine-tuned VGGT with LoRA (rank 16, 1{,}500 steps) on print and scene twins, with the
checkpoint chosen on the development set under a scene criterion like the rule's. On the test twins it lowers
the prints read as 3D at \(s=0.08\) from 84\% / 75\% to 41\% / 49\% and at \(s=0.16\) from 83\% / 72\% to
20\% / 36\%, but real TUM scenes read as 3D fall from 94\% to 88\% pooled and from 89\% to 74\% at \(s=0.01\). About
90\% of this loss comes from three recordings, which the development set did not show. ETH3D scenes do not change.
\method on top of the retrained model reaches 6\% / 10\% at \(s=0.08\), with the same TUM scene loss.

\paragraph{Test-time adaptation} We ran Test3R~\cite{yuan2025test3r} on DUSt3R with its released code and default
settings (prompts in 24 layers, one epoch over the 64 frame triplets of a window, prompts reset for every window) on a
random sample of 1{,}300 test windows (\(s=0.04\)--0.16, plus 100 rotation-only scenes), read once. It does what it is
built for: the disagreement between DUSt3R's pairwise point maps falls 2.3-fold, on 95\% of the windows. The prints stay
3D (77\% / 73\% \(\rightarrow\) 76\% / 68\% at \(s\ge0.04\); 74\% / 75\% \(\rightarrow\) 76\% / 71\% at \(s=0.08\)), and it
costs 0.4 / 6.6 points of real scenes pooled and 2.1 / 9.2 at the worst shift. On the same
windows \method leaves 15\% / 9\% of the prints 3D at a scene cost of 0.0 / 0.4 points.

\paragraph{VGGT-\(\Omega\)} We use the released 1B checkpoint of VGGT-\(\Omega\)~\cite{wang2026vggtomega} at 512 pixels,
under the FAIR Noncommercial Research License. It was added after the other seven models, whose numbers did not
change. On rendered twins its \(d'\) reaches 0.77 [0.60, 0.97] at \(s=0.64\) (165 items). Its own confidence is the best
self-check of any model (AUROC 0.70 [0.64, 0.77] at \(s=0.08\)), still far below the \method score on the same windows
(0.91 [0.89, 0.93]; \cref{tab:supp_selfcheck}).

\paragraph{Probe} A logistic regression on the mean of frame-0 patch tokens, per block, trained and tested in five
folds split by scene, on all real-frame twins at a given shift. At \(s=0.04\), VGGT's blocks stay at 0.50--0.56 up to
the tenth, rise to 0.72 at the first global-attention block and 0.93 at block 14, and reach 0.96--0.98 from block 16 on.
For \(\pi^3\), the probe reaches 0.90 at block 15 and 0.96 at block 17. At \(s=0.01\) the last blocks give 0.85 / 0.79 (VGGT /
\(\pi^3\)), at \(s=0.08\) 0.98 / 0.98. Controls: at \(s=0\), 0.50 in every block; randomly initialised networks (two
seeds each) 0.50--0.51; a randomly initialised VGGT on top of trained DINOv2 features 0.50; pixel statistics
0.51--0.53; a classical two-view SIFT statistic 0.95. \emph{Transfer to real data.} The probe's decision
does not transfer from twins to real data. On real phone sweeps it still ranks the 13 screens above the 12 rooms (AUROC
1.00), yet at the threshold fixed on twin development data (2\% false alarms there) it flags 1 screen where \method
flattens 7, it scores near-static real views as prints (60\% of the real OULU faces, which \method never flattens), and
over all real sets its AUROC is 0.62 (0.50 at \(s\ge0.04\)). For this test the probe was refit
on all real-frame twins at \(s=0.04\) (it reproduces 0.97) and its thresholds were fixed on the twin development set
before any real set was read, although the sets themselves had been read before. At a low trigger threshold that catches 95\%
of development prints, it also flags 53\% of development scenes at \(s=0.04\), 44\% of ARKit rooms with a television and 95\% of
the real OULU faces, so it is no cheap trigger either. The phone sample is small (13 screens and 12 rooms in four
places), and the rule's decisions come from H100 runs while the probe scores come from A100 runs.

\paragraph{Curled prints and screen glare}\label{sec:supp_hard} With the same phone we filmed the 11\(\times\)17\,in
print of one corridor curled by about 1.5--2\,cm and by less, and the photo of a second corridor shown full screen on a
glossy laptop with a lamp's glare across it, each with a small, medium and large slide and a turn (clips chosen by the
frozen rule of the print clips before any model was run). VGGT reads all 12 clips as 3D, with a relief of 0.5--1.3
times that of the room. The rule flattens 3 of 4 clips of each curl and 2 of 4 of the screen (8 of 12, Wilson 95\%
[39, 86]\%). It keeps both largest slides of the curls (the regional check, as for the three flat prints it keeps) and
the medium slide of the screen, and it abstains on the smallest screen slide. None of the 8 room clips filmed with them is
flattened.

\paragraph{Camera compensation per model} On real-frame twins, seven models give prints only 0.14--0.55 of the camera translation they give the scene twin, whose translation is close to the true length. DUSt3R is left out of \cref{fig:know}b because its global alignment inflates the translation on both twins. Even so, it gives prints only 58--78\% of the scenes' translation.

\paragraph{Camera repair, details} \Cref{tab:cameras} gives means over windows. On the 94 flattened 3DVI stereo pairs
(45 scenes) the frozen pipeline lowers VGGT's rotation error from 1.6\(^\circ\) to 0.15\(^\circ\) and its direction
error from 22\(^\circ\) to 1.0\(^\circ\); the direction is worse on none of the pairs and the rotation on one. On the
real scenes the rule flattens by mistake (\(s>0\); 9--123 windows per model and set) the cameras are not repaired: the
rotation error rises in most models (VGGT on ETH3D: 1.4\(^\circ\) to 3.0\(^\circ\)) and falls only for DUSt3R. Most
95\% intervals of the direction change contain zero.

\paragraph{Intervals and pure rotations for \cref{tab:models}} \Cref{tab:supp_models_ci} gives every cell of
\cref{tab:models} with its interval, the share of real scenes the rule flattens at \(s>0\), and the scenes it flattens
when the camera only rotates (\(s=0\)), which the scene cost of \cref{tab:models} does not count.

\paragraph{Known cameras} On rendered twins, with ground-truth intrinsics and poses, MapAnything's shift at which
prints drop below half moves from beyond 0.64 to 0.069, and its prints read as 3D at \(s=0.08\) fall from 95\% to 43\%,
while intrinsics alone change nothing. Pi3X and DUSt3R (poses fixed in global alignment) barely change. On real-frame twins
the same conditioning helps much less (\cref{tab:supp_cameras}; one pre-specified test read). At \(s=0.08\),
MapAnything's prints go from 94\% to 69\% / 77\%, and at \(0.04\le s\le0.16\) no condition, GT included, brings them
below half. The cameras that \method repairs, or that the gated classical test estimates, lower them by 12--16 points
without changing any real scene; the same classical cameras without the gate flatten 8--10\% of real scenes. The model
follows the cameras it is given (direction of travel 79\(^\circ\) / 83\(^\circ\) \(\rightarrow\) 7\(^\circ\) /
15\(^\circ\) with ours) but keeps much of the relief.

\paragraph{Composites} Real-frame twins in which the picture is pasted into the scene: in-scene pictures are read as
3D in 11--18\% of the cases at \(s\ge0.04\) and 20--27\% at \(s=0\); pictures that fill frame 0 but whose surroundings
enter the later frames, in 43\% / 51\%; print twins, which fill every frame, in 84\% / 74\%.

\paragraph{Real flat surfaces} Of the 455 3DVI stereo pairs, 198 show a screen, on which VGGT draws only a slight
relief and the rule fires on 0--1\%. This is why the share flattened over all pairs (21\%) is lower than on paper
(23\%) and posters (45\%). Over the 255 3DVI multi-view windows the rule flattens 33\% and lowers the predicted over
true relief from 2.1 to 0.9. On OULU-NPU, VGGT gives printed faces a clear relief (59\%, against 93\% of the real
faces), but the phone barely moves (median \(s=0.007\), 90\% of windows below 0.02). So this set shows that VGGT draws
relief on a print, not that the rule stops such an attack. The rule flattens none of 13 real ETH3D keyframe sequences.

\paragraph{Failure cases}\label{sec:supp_failures} \method does not ask whether a scene is flat. It asks whether a plane, with its own
cameras, explains the measured motion better than the model's own relief, and it acts only when the motion shows
translation. It errs where one of these premises fails. \Cref{fig:supp_failures} shows one example of each of the
three failures of \cref{sec:real}.
\emph{Too little translation.} A short slide past a nearby screen moves the picture almost as a turn would, so the gate
stays shut and the model's output is kept. Only 8 of the 17 screen clips are flattened, every one with \(s\ge0.21\).
The same holds for prints below \(s\approx0.02\) (\cref{sec:smalls}).
\emph{A model camera or relief far from the truth.} The motion of a pure rotation is a homography, which a plane with
free cameras can reproduce. When a model's focal length is two to three times too short, the gate's rotation fit,
which searches only 0.8--1.25 times that focal length, leaves a residual. The gate reads it as translation, and the
plane beats the model's relief. This is how MapAnything, CUT3R and DUSt3R lose rotation-only ETH3D scenes
(\cref{sec:supp_ext}). Their other lost scenes come from a few recordings where they predict two or more times the
true relief. The few ARKit rooms that VGGT's output loses (1.2\% of the windows of rooms with a television) sit mostly
at the smallest shifts (3.3\% at \(s=0.01\)). This is not the focal error above: VGGT's focal length is close to the
truth on these windows (median ratio 0.95, none outside the gate's search), and the wider focal search changes none of
the 2{,}658 decisions.
\emph{Two planes that fit alike.} A plane's homography has two valid decompositions, and plane-twin selection keeps the
one with the lower robust cost, a cue chosen on posters during development. On the 9 TUM floor windows the
rule flattens, the first decomposition was the right one in all 9, and the cue switches 3 of them to the wrong twin:
the floor is rightly flat but tilted the wrong way.
Last, the regional check is conservative by design: one cell that keeps relief is enough to keep the output, which is
why the rule keeps 3 of the 16 phone print clips (largest regional gain 0.40--0.58).

\paragraph{Pictures in the wild} On real videos of pictures, posters and screens, cropped so that the target fills
the frame, VGGT reads 7\% [3, 13] of 281 PlanarTrack~\cite{liu2023planartrack} windows as 3D at \(s\ge0.04\), and 2\%
of 58 POT-210~\cite{liang2018planar} poster windows. Its errors there gather in a few sequences of pictures showing deep
scenes and at small shifts (24--29\% at \(s<0.04\)). The rule flattens 11\% of the PlanarTrack windows at
\(s\ge0.04\), all of them truly flat. Our phone clips of rooms shown on a monitor or printed on paper, which VGGT reads as 3D, show pictures of deep
scenes, the kind in which these errors gather.

\begin{figure*}[t]
\centering
\includegraphics[width=\linewidth]{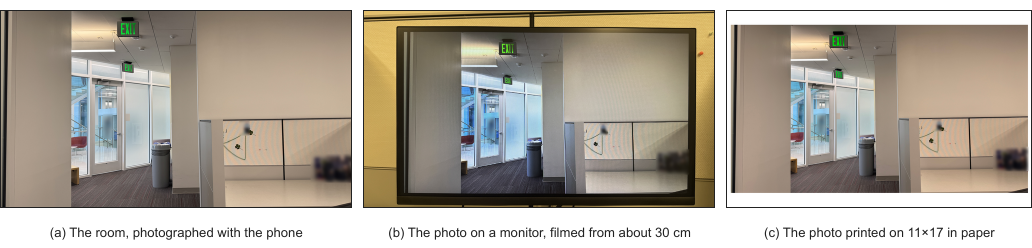}
\caption{\textbf{Making the phone twins} (the corridor). (a)~We photograph the room from the start position and film
it with the phone. (b)~We show the same photo full-screen on a monitor and film it from about 30\,cm. (c)~We print
it in colour on 11\(\times\)17\,in paper, tape it flat on a wall and film it the same way.}
\label{fig:phone_setup}
\end{figure*}

\begin{figure*}[t]
\centering
\includegraphics[width=\linewidth]{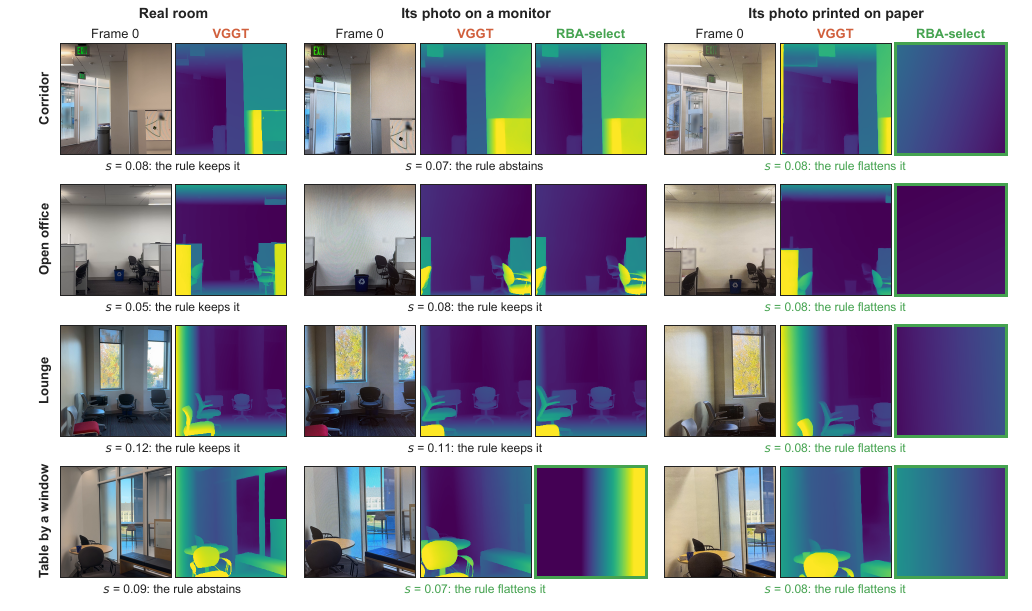}
\caption{\textbf{Phone twins of the four rooms}, one slide per room and twin, the one with \(s\) nearest 0.08.
Depth maps: bright = near, each row of a twin on the colour scale of its VGGT map. VGGT reads every print and
screen as deep as its room. \method flattens all four prints (green frame) and leaves the real rooms as they are. On
the monitors it flattens one of four at this shift, and every screen clip with \(s\ge0.21\).}
\label{fig:phone_twins}
\end{figure*}

\paragraph{Phone twins on a monitor and on paper} In each of four rooms we took a photo from the start position and
filmed three sideways slides and one turn with an iPhone 15 Pro (4K, 30\,fps, \(s\) up to 0.14). We then showed each
photo full-screen on a monitor, printed it in colour at 11\(\times\)17\,in and taped it flat on a wall, and filmed both
from about 30\,cm with the same kinds of motion. For these clips, \(s\) is the image motion divided by the focal length.
VGGT reads all 16 room clips, all 17 screen clips and all 16 print clips as 3D, and it reads a print about as deep as
its room (ratio of reliefs 0.69--1.25, median 0.95). The rule flattens none of the room clips, 8 of the 17 screen clips
(every one with \(s\ge0.21\); smaller slides past the screen mostly leave the gate shut) and 13 of the 16 print clips:
all four turns and 9 of 12 slides, from \(s=0.04\) to 0.18. The three print clips it keeps (\(s=0.09\)--\(0.14\)) fail
the regional check. \Cref{fig:phone_setup} shows how one room becomes its two twins, and \cref{fig:phone_twins}
shows one slide near \(s=0.08\) of every room and twin, chosen by this rule before drawing.

\paragraph{Pure rotations} On rendered rotation-only twins (2 to \(20^\circ\)), base VGGT reads 98\% of both twins as
3D at every angle, the right answer for a scene and the wrong one for a print, since no motion can tell them apart. The rule
flattens none of 1{,}320 such sequences.

\paragraph{Figure examples} \Cref{fig:teaser} shows the ETH3D twin \texttt{eth-einsteingloballightchanges1\_0691} at
\(s=0.08\): among the 160 TUM and ETH3D prints at this shift that VGGT reads as 3D and \method flattens with the right
plane twin, with at most \(6^\circ\) of camera rotation and a scene twin of clear relief, the one whose image shift
differs most between near and far points. In \cref{fig:qualitative}, the 3DVI poster is the median case by excess relief
among the 69 flattened posters and the ETH3D print twin the median case among the 670 flattened ones. The phone clips
are the slide with \(s\) nearest 0.08 of the real corridor, of its paper print and of the open office, and the one
corridor slide past the monitor that the rule flattens (\(s=0.21\)). In \cref{fig:supp_failures}, the TUM floor is the
middle one of the three windows with a wrong plane twin, the ARKit room one of the 31 windows flattened by mistake, and
the monitor clip the corridor slide with \(s\) nearest 0.08.
\Cref{fig:know}a shows \texttt{tum-fr3-teddy\_1029} at \(s=0.08\), chosen for legibility and not as a median case.

\paragraph{Prevalence} In ARKitScenes, 39\% of 5{,}047 scans contain a television or monitor, and a screen covers at least
10\% of the frame in 1.5\% of all frames and at least half of it in 0.03\% (upper bounds, occlusion ignored). In
Hypersim, pictures, screens and whiteboards together cover at least 10\% of the frame in 1.4\% of frames and at least
half of it in 0.01\%.

\FloatBarrier
\section{Runtime}
\label{sec:supp_runtime}

Because frame-filling pictures are rare, a nearly free trigger, such as a classical plane test on the flow, could
select the few suspicious windows and run the check only there. We did not build this cascade.

\begin{table}[h]
\centering
\caption{Time per 4-frame window in seconds, on one NVIDIA H100 (flow) plus a CPU solver, over 14{,}668 real-frame windows per model; ``Model only'': the model's own inference.
The logged runs also computed diagnostics that the rule does not need, so these are upper bounds. VGGT-\(\Omega\) was not timed.}
\label{tab:runtime}
\small
\begin{tabular}{@{}lccc@{}}
\toprule
Model & Ours, median & 90th pct. & Model only \\
\midrule
VGGT        & 2.97 & 6.13 & 0.15 \\
\(\pi^3\)   & 2.44 & 4.72 & 0.10 \\
Pi3X        & 2.49 & 4.90 & 0.17 \\
MapAnything & 2.84 & 5.79 & 0.09 \\
DA3         & 3.33 & 6.65 & 0.16 \\
CUT3R       & 3.22 & 6.18 & 0.42 \\
DUSt3R      & 2.84 & 5.84 & 3.92 \\
\bottomrule
\end{tabular}
\end{table}

\FloatBarrier
\end{document}